\documentclass[lettersize,journal]{IEEEtran}
\usepackage{amsmath,amssymb,amsfonts}
\usepackage{algorithmic}
\usepackage{algorithm}
\usepackage{array}
\usepackage[caption=false,font=normalsize,labelfont=sf,textfont=sf]{subfig}
\usepackage{textcomp}
\usepackage{stfloats}
\usepackage{url}
\usepackage{verbatim}
\usepackage{graphicx}
\usepackage{booktabs}
\usepackage{float}

\usepackage{cite}
\usepackage{placeins}
\begin{document}

\title{MT-RWM: A Multi-Terrain Robotic World Model for Sample-Efficient Training of Quadrupedal Locomotion Policies}

\author{Yifan Liu,~\IEEEmembership{Member, IEEE}, Fangyi Dai, Shiyuan Wang, Jiacai Wang, Changxin Huang, \\Yang Cong,~\IEEEmembership{Senior Member, IEEE}
\thanks{Yifan Liu, Fangyi Dai, Shiyuan Wang, Jiacai Wang and Yang Cong are with the School of Automation Science and Engineering, South China University of Technology, Guangzhou, 510641, China (e-mail: yifanliu@scut.edu.cn, fdaiaa@connect.ust.hk, 202330332741@mail.scut.edu.cn, 202620118791@mail.scut.edu.cn, congyang81@gmail.com).}
\thanks{Changxin Huang is with the School of Artificial Intelligence, Shenzhen University, Shenzhen, 518060, China (e-mail: huangchx@szu.edu.cn).}}

\markboth{Journal of \LaTeX\ Class Files,~Vol.~14, No.~8, August~2021}%
{Shell \MakeLowercase{\textit{et al.}}: A Sample Article Using IEEEtran.cls for IEEE Journals}

\maketitle

\begin{abstract}
Robotic world models can reduce the physics-simulator interactions and time required to train quadrupedal locomotion policies. However, learning accurate world models across diverse terrains remains challenging because of diverse contact dynamics. Terrain geometry also changes foot contact timing, making abrupt joint-velocity changes at touchdown difficult to predict. To address these challenges, this paper presents the Multi-Terrain Robotic World Model (MT-RWM) and an associated policy training framework. MT-RWM comprises a variational autoencoder-based terrain geometry encoder, the Action-Query-Based Primary World Model (AQPWM), and the World Model Local Corrector (WMLC). AQPWM combines encoded terrain representation with recent state-action history through a causal Transformer encoder and an action-query decoder to predict the next robot state, foot contacts, and terrain latent. WMLC then corrects the initial predicted state to improve consistency with foot contact constraints. We further develop the training framework for proprioceptive locomotion policies by integrating MT-RWM, Proximal Policy Optimization (PPO), and the teacher-student framework. Results show that MT-RWM achieves the lowest prediction error among the evaluated baselines and substantially reduces the physics-simulator interactions required for policy training. In real-world experiments, the resulting policy, trained with only 4 million physics-simulator interactions, achieves better control performance than a PPO baseline trained with 200 million interactions.
\end{abstract}

\begingroup
\renewcommand{\abstractname}{Note to Practitioners}
\begin{abstract}
Rapid development and deployment of reliable quadrupedal locomotion policies are important for factory inspection, infrastructure monitoring, and field exploration. This paper is motivated by the extensive data and physics-simulator interactions required to train quadrupedal locomotion policies across diverse terrains, which increase development costs and training time. To address this problem, we develop a Multi-Terrain Robotic World Model, which serves as a neural simulator, as well as a world model-based RL training framework. The framework replaces most physics-simulator interactions with model-generated trajectories, allowing reliable locomotion policies to be learned with fewer interactions, and can help engineers develop locomotion policies more quickly when preparing robots for deployment on new terrains. Real-world experiments further demonstrate that a policy trained with 4 million physics-simulator interactions during policy training achieves better performance than a baseline trained with 200 million interactions. 
Moreover, the resulting locomotion policy is easy to deploy, as it uses only proprioceptive information. The proposed method could also be adapted to other types of mobile robots operating across diverse terrains.
Although the framework supports rapid development of locomotion policies for diverse terrains, a substantial change in payload can alter the robot’s dynamics and degrade both world model accuracy and policy performance. Future work will integrate the adaptive control methods into the proposed world model and training framework so that the robot can adjust its locomotion in real time as its payload changes.
\end{abstract}
\endgroup


\section{Introduction}
\IEEEPARstart{Q}{uadrupedal} robots have considerable potential for automating
industrial inspection, infrastructure monitoring, and field
exploration, where reliable operation in these applications requires stable locomotion across diverse terrains, including uneven ground, slopes, and stairs \cite{jfr_Inspection,ANYmal,tase_motl}.
In recent years, reinforcement learning (RL) has enabled proprioceptive locomotion policies that allow quadrupedal robots to traverse challenging terrain while reducing reliance on exteroceptive sensing, thereby mitigating the effects of illumination changes and vegetation-induced occlusion on locomotion control \cite{Lee}. However, RL-based locomotion policy training typically requires extensive interaction with simulation or real-world environments due to the high-dimensional, nonlinear dynamics of quadrupedal robots and the diversity of terrain conditions. Such extensive interaction increases computational and data collection costs, making it difficult to rapidly update locomotion policies and adapt them to new scenarios \cite{legged_rl}.

In recent years, world models have been developed rapidly \cite{hafner2019learning,world_model_simreal}. Once sufficiently accurate, a learned world model can serve as a neural simulator, replacing costly environment interactions with model-generated rollouts for RL policy training \cite{janner2019mbpo,hafner2020dream}. More recently, the Robotic World Model (RWM) extended this idea to high-dimensional robotic systems, including quadrupedal robots \cite{li2025robotic}. It learns a world model of quadrupedal robot dynamics on flat terrain, substantially reducing the number of simulation interactions required for locomotion policy training. However, the original RWM considers only single flat terrain. In addition, our preliminary experiments show that its prediction accuracy decreases substantially when applied to complex multi-terrain environments, even when terrain height maps are incorporated into its inputs. The resulting prediction errors, in turn, degrade the performance of locomotion policies trained within the learned environment.

\begin{figure}[tb]
\centering
\includegraphics[width=0.8\columnwidth]{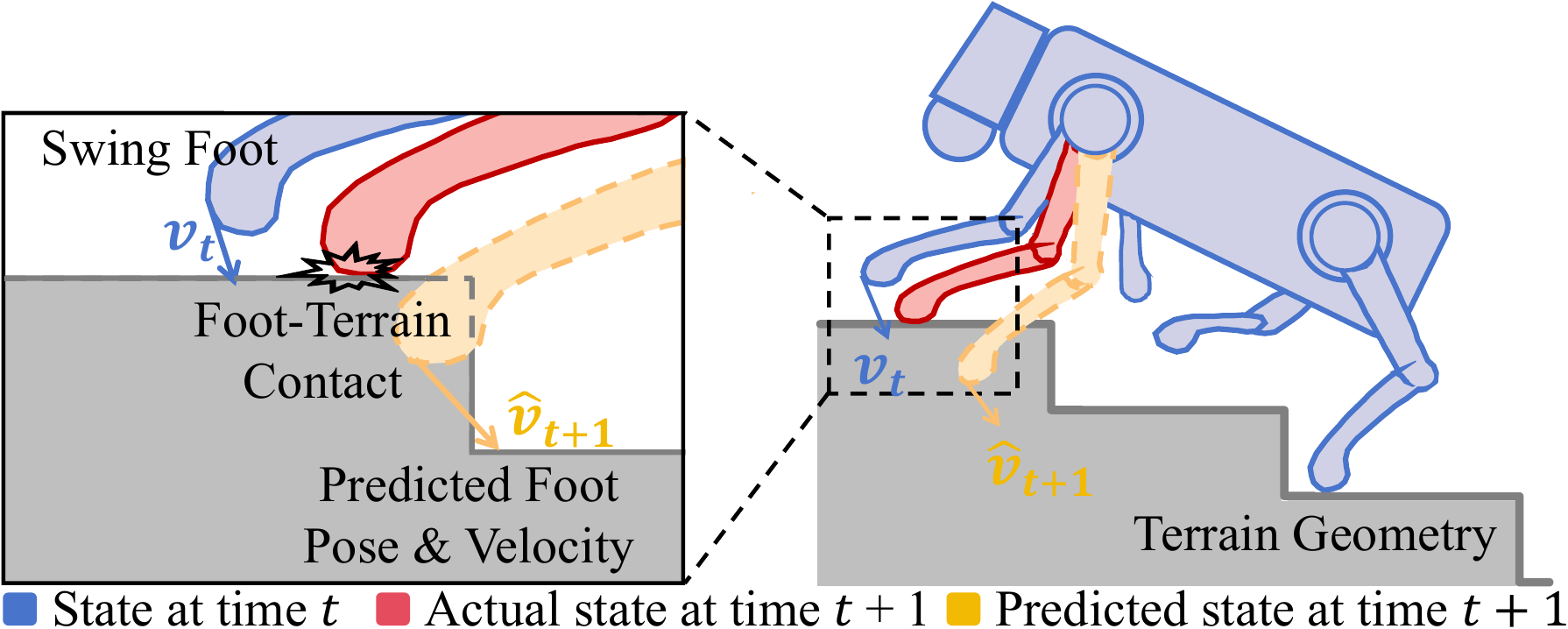}
\caption{Illustration of prediction errors around foot-terrain contact transitions.}
\label{fig:terrain_contact}
\end{figure}

\textbf{What makes learning the robotic world model for quadrupedal locomotion across diverse terrains substantially more challenging than learning one on flat ground?} We attribute this difficulty to two main factors. First, terrain diversity requires a single world model to capture a broader range of contact dynamics and generalize across terrain conditions. Second, quadrupedal locomotion involves discrete transitions between swing and stance, with impacts causing rapid velocity changes. On rough terrain, terrain geometry affects when and where each foot contacts the ground, making these transitions harder to predict. As illustrated in Fig.~\ref{fig:terrain_contact}, a model may predict continued downward motion while the foot has already contacted the ground surface. Even small errors in predicting contact timing can therefore lead to large joint-velocity prediction errors. When these transitions are not adequately resolved, a regression-based model may produce averaged predictions inconsistent with the constraints imposed by the actual contact conditions of each foot. \textbf{Based on the above analysis, we hope to train and incorporate a learned projection model that refines the initial state predictions around contact transitions}, aiming to improve their consistency with the actual foot-terrain contact constraints and thereby reduce prediction errors in the multi-terrain world model for quadrupedal robots. The resulting multi-terrain world model can provide more accurate rollouts for RL policy training, reducing the number of training interactions required to learn quadrupedal locomotion policies across diverse terrains.

\begin{figure*}[tb]
\centering
\includegraphics[width=0.95\textwidth]{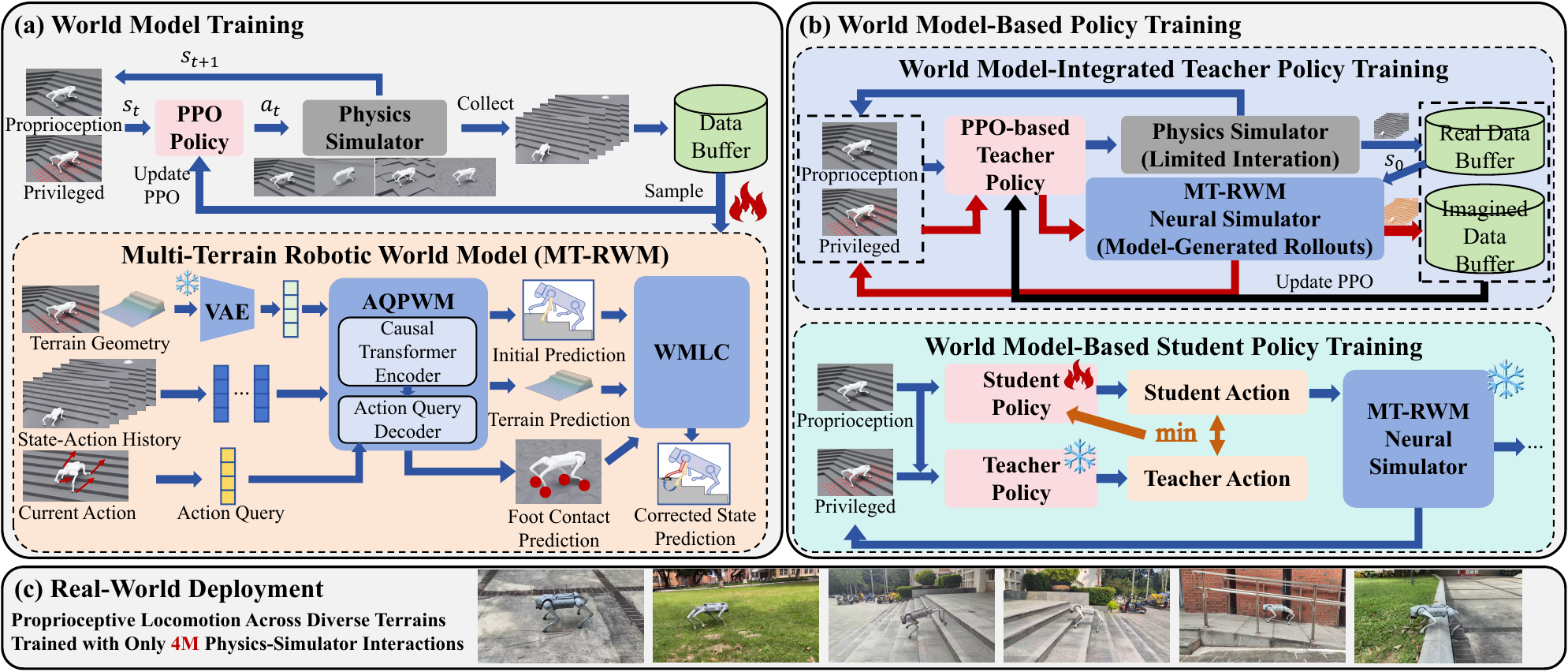}
\caption{Overview of the proposed MT-RWM and world-model-based policy training framework}
\label{fig:framework}
\end{figure*}

Motivated by this insight, we develop the Multi-Terrain Robotic World Model (MT-RWM) and an associated training framework for quadrupedal multi-terrain locomotion. MT-RWM consists of three main components: (1) a variational autoencoder (VAE)-based terrain geometry encoder, (2) the \textbf{A}ction-\textbf{Q}uery-Based \textbf{P}rimary \textbf{W}orld \textbf{M}odel (AQPWM)
, and (3) the Projection-Based \textbf{W}orld \textbf{M}odel \textbf{L}ocal \textbf{C}orrector (WMLC). MT-RWM can improve prediction accuracy and serves as a neural simulator for policy training. We then integrate it with PPO and the teacher-student training framework to train proprioceptive locomotion policies for quadrupedal robots across diverse rugged terrains. The overview of the framework can be seen in Fig.~\ref{fig:framework}.
The main contributions of this work are summarized as follows:

\begin{itemize}
    \item We propose MT-RWM, a world model for quadrupedal locomotion across diverse terrains that combines a VAE-based terrain geometry encoder, the AQPWM, and the WMLC, achieving the highest prediction accuracy among the evaluated world-model baselines.
    \item We develop a world-model-based teacher-student training framework for learning proprioceptive quadrupedal locomotion policies across diverse terrains. The framework employs MT-RWM as a neural simulator for PPO-based teacher policy optimization and student policy distillation, replacing most physics-simulator interactions with model-generated rollouts. Trained with only 4 million physics-simulator interactions, the resulting policy achieves lower forward-velocity tracking errors across the evaluated real-world terrains than a PPO baseline trained with 200 million interactions.
    \item  We introduce WMLC, a projection-based local corrector that corrects the initial state predictions to reduce state prediction errors around contact transition.
    We also develop AQPWM, a Transformer-based primary world model comprising a causal Transformer encoder and an action-query decoder. Ablation studies demonstrate that both components improve state-prediction accuracy.
    
\end{itemize}

The paper is organized as follows. The section \uppercase\expandafter{\romannumeral2} reviews the related works. The section \uppercase\expandafter{\romannumeral3} presents the background and preliminaries. The section \uppercase\expandafter{\romannumeral4} introduces MT-RWM, while \uppercase\expandafter{\romannumeral5} describes the world-model-based policy training framework. Comparisons and experiments are given in \uppercase\expandafter{\romannumeral6}. Finally, conclusions are given in Section \uppercase\expandafter{\romannumeral7}.

\section{Related Works}

\subsection{Quadrupedal Robots and Locomotion Control}
Research on quadrupedal robots has attracted considerable attention in recent years. Most of them focused on dynamic locomotion, terrain perception, RL, navigation, and sim-to-real transfer \cite{10449722,tase_leg_perception,Lee,tase_leg_nav,legged_loco}. 
Early studies used whole-body control, contact-dynamics modeling, and model predictive control to improve stability under dynamic gaits, external disturbances, and complex contact conditions. Platforms such as ANYmal provided a basis for evaluating these methods in unstructured environments \cite{ANYmal,Neunert,Bellicoso}. 
In recent years, researchers applied RL and sim-to-real transfer to agile locomotion, terrain perception, and foothold optimization \cite{Jenelten}. Many studies have also investigated quadrupedal locomotion control in complex terrain. For example, teacher-student learning distills a teacher's policy, which has access to privileged terrain information, into a student policy with limited observations. This enables blind locomotion over gravel, stairs, and slopes. Later work combined depth perception, elevation maps, and proprioception to improve perceptive locomotion across outdoor terrain \cite{Miki}.
In addition, several studies have explored Mixture-of-Experts (MoE) architectures for quadrupedal locomotion control. These methods combine multiple skill-specific policies through a gating mechanism, allowing a single controller to adapt to different gaits, tasks, or terrains \cite{MOE/scirobotics,10801816,11246585}. 

\subsection{World Models for Robots}
In recent years, world models have attracted growing interest in robotics \cite{review_2026_wm}. By learning how the environment evolves in response to actions, they enable agents to reason about possible future states and support model-based planning and policy learning. In addition, world models can potentially reduce the need for costly real-world interactions. 

Robotic research based on world models can be broadly grouped into several categories. 
The first category uses image generative models to predict future trajectories. The second category comprises model-based RL methods that learn compact latent dynamics. The third uses learned dynamics models as simulators or to generate training rollouts for policy optimization. 
Specifically, first, some diffusion-based world models use generative models to represent the distribution of possible future observations. During inference, the model gradually denoises a random sample into a coherent prediction, allowing generation to be conditioned on goals, returns, actions, or other constraints~\cite{zhu2025uwm}. For example, Decision Diffuser generates complete trajectories for offline decision-making, while Video Diffusion Models focus on predicting future video frames\cite{ajay2023decision,ho2022video,micheli2023transformers,NEURIPS2024_6bdde037}.

Second, model-based RL methods incorporate learned dynamics models into the control and policy-learning process. These models predict action-conditioned future states and are used either for online planning or for generating imagined rollouts to train policies. For example, TD-MPC learns a latent dynamics model together with reward and value functions and uses Model Predictive Path Integral (MPPI) to plan short action sequences \cite{pmlr-v162-hansen22a}. TD-MPC2 extends this framework with improved representation learning and multi-task training \cite{ICLR2024_cf73d57b}. Meanwhile, the Dreamer family proposes the recurrent state-space model (RSSM)-based world models and trains policies on imagined trajectories generated by the learned model \cite{hafner2021mastering,hafner2025mastering}. Building on this foundation, DayDreamer applies the same latent-imagination framework to physical robots  \cite{wu2022daydreamerworldmodelsphysical}.

The third line of work uses learned dynamics models as neural simulators for policy optimization. RWM proposes a GRU-based recurrent model to predict future robot states and combines it with MBPO-PPO for policy learning \cite{li2025robotic,li2026uncertaintyaware}.
RWM is the work most closely related to ours, and its studies mainly consider single flat terrain. However, extending world-model training to multiple and complex terrains substantially increases the difficulty. 
Therefore, based on RWM and considering the characteristics of multi-terrain environments, we propose MT-RWM and world model-based teacher-student policy training framework for multi-terrain locomotion. 

\section{Background}
\label{sec:background}

\subsection{Robotic World Model}
\label{sec:rwm}
World models approximate environment dynamics and facilitate policy optimization by simulating future interactions in imagination. RWM~\cite{li2025robotic} learns an autoregressive neural dynamics model that uses recent observation-action histories to account for partial observability and generates multistep imagined trajectories for policy optimization. Its $k$-step prediction is expressed as
\begin{equation}
o'_{t+k}\sim p_{\phi}\!\left(
\cdot\mid o_{t-M+k:t},o'_{t+1:t+k-1},
a_{t-M+k:t+k-1}
\right),
\label{eq:rwm-transition}
\end{equation}
where $p_{\phi}$ is the world model with parameters $\phi$, $o_t$ and $a_t$ are the observation and action at time $t$, $o'_{t+k}$ is the predicted observation at rollout step $k$, and $M$ is the history length. A subscript range $i:j$ denotes a sequence from time $i$ to $j$. The prediction history combines recorded observations $o_{t-M+k:t}$ with preceding model predictions $o'_{t+1:t+k-1}$, thereby feeding each prediction back into subsequent model inputs. RWM uses a gated recurrent unit to encode the history, predicts the next observation, and estimates privileged variables $c_t$ through an auxiliary head. The model is optimized over a prediction horizon of $N$ steps using
\begin{equation}
\mathcal{L}_{\mathrm{RWM}}
=
\frac{1}{N}
\sum_{k=1}^{N}
\alpha^{k}
\bigl[
\mathcal{L}_{o}(o'_{t+k},o_{t+k})
+
\mathcal{L}_{c}(c'_{t+k},c_{t+k})
\bigr],
\label{eq:rwm-training}
\end{equation}
where $\mathcal{L}_{\mathrm{RWM}}$ is the training loss, $\mathcal{L}_{o}$ and $\mathcal{L}_{c}$ measure the observation and privileged-information prediction errors, respectively, $c'_{t+k}$ is the predicted privileged information, and $\alpha$ is a temporal decay factor.

The original RWM studies quadrupedal locomotion on flat terrain. However, accurate world-model prediction becomes more
challenging across diverse terrains, as discussed in the Introduction section. To address these challenges, we propose MT-RWM as a multi-terrain extension of RWM and develop a world-model-based teacher-student policy training framework that uses MT-RWM as a neural simulator to learn proprioceptive locomotion policies.

\section{Multi-Terrain Robotic World Model}
\label{sec:mtrwm}
This section presents MT-RWM, a world model that serves as a neural simulator for training proprioceptive locomotion policies across diverse terrains. As shown in Fig.~\ref{fig:framework}, MT-RWM consists of a VAE-based terrain geometry encoder, AQPWM, and WMLC. The encoder provides a compact representation of local terrain geometry. AQPWM combines a causal Transformer encoder with an action-query decoder to generate initial predictions of the robot's next proprioceptive state, foot contacts, and terrain latent. WMLC then corrects the initial state prediction to be more consistent with the foot-terrain contact constraints around contact transitions. 

At each prediction step, MT-RWM takes a history of $M$ pairs of proprioceptive states and actions, the current action $a_t$, and the current terrain latent $z_t$ as inputs. The robot's proprioceptive state $s_t\in\mathbb R^b$ comprises the base linear and angular velocities, projected gravity, joint positions, joint velocities, and joint torques. The action $a_t\in\mathbb R^u$ is the joint-position command, and the contact vector $c_t\in\{0,1\}^4$ indicates whether each foot is in contact with the terrain. The local terrain geometry $h_t\in\mathbb R^{v\times w}$ is represented by the terrain latent $z_t\in\mathbb R^\ell$.

\subsection{VAE-Based Terrain Geometry Encoder}
\label{sec:terrain}
On rough terrain, local terrain geometry affects when and where each foot contacts the ground. The terrain geometry $h_t\in\mathbb R^{v\times w}$ is available as privileged information in simulation. We use a VAE~\cite{kingma2014autoencoding} to compress $h_t$ into a compact terrain representation for AQPWM and WMLC.
Before encoding, each entry of $h_t$ is clipped to $[-1,1]$. Let $z_t\in\mathbb R^{\ell}$ denote the latent variable of the terrain geometry. We use a standard normal prior $p(z_t)=\mathcal{N}(0,I)$, and a diagonal Gaussian approximate posterior parameterized by the encoder:
\begin{equation}
q_{\psi}(z_t\mid h_t)
=
\mathcal{N}\!\bigl(
\mu_{\psi}(h_t),
\operatorname{diag}(\sigma_{\psi}^{2}(h_t))\bigr),
\label{eq:vae-posterior}
\end{equation}
where $\psi$ denotes parameters of the encoder and decoder, $\mu_\psi(h_t)$ and $\sigma_\psi(h_t)$ are the
predicted mean and standard deviation vectors. The latent $z_t$ can be decoded to reconstruct the terrain geometry as $\hat h_t$. Moreover, the VAE is trained on an offline dataset collected by a PPO policy using
\begin{equation}
\mathcal L_{\mathrm{VAE}}
=
\|h_t-\hat h_t\|_2^2
+
\beta D_{\mathrm{KL}}\!\left(
q_\psi(z_t\mid h_t)\,\|\,p(z_t)
\right),
\label{eq:vae}
\end{equation}
where $\beta$ controls the KL regularization. After training, the VAE is then frozen for all subsequent training stages.

\subsection{Action-Query-Based Primary World Model}
\label{sec:transformer}
\begin{figure*}[tb]
\centering
\includegraphics[width=0.9\textwidth]{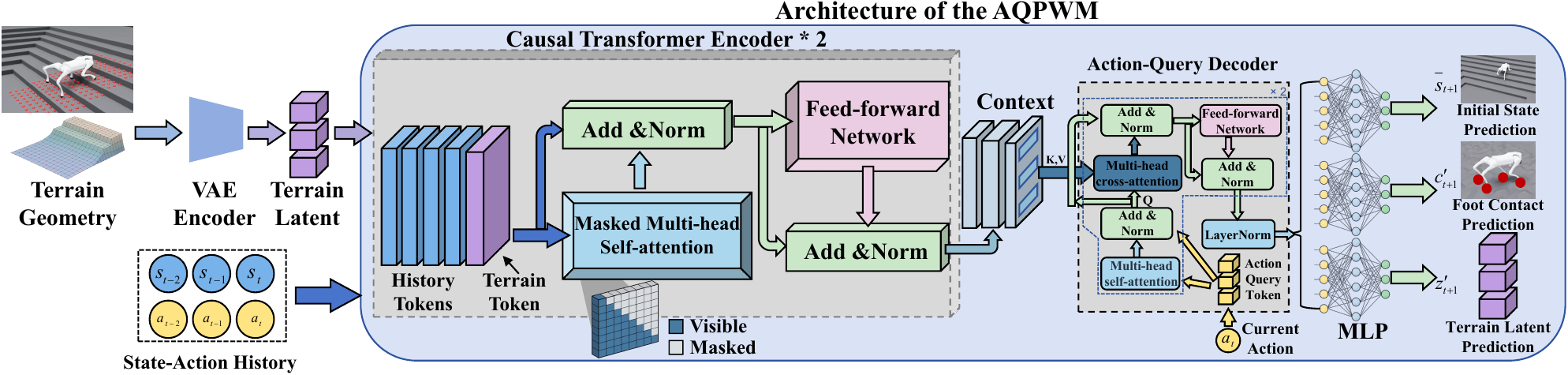}
\caption{Architecture of the AQPWM.}
\label{fig:aqpwm}
\end{figure*}

AQPWM is composed of a causal Transformer encoder and an action-query decoder, as shown in Fig.~\ref{fig:aqpwm}. It generates an initial prediction of the next proprioceptive state, foot contacts, and terrain latent using a history of $M$ pairs of proprioceptive states and actions, the current action $a_t$, and the current terrain latent $z_t$ encoded by VAE. The encoder constructs a context representation from the state-action history and the terrain latent. The decoder embeds the current action as a query token and reads this context through cross-attention to obtain an action-conditioned representation. The MLP then maps this representation to the initial prediction of the next proprioceptive state, the predicted foot contacts, and the next terrain latent.

Given a history length $M$, the sequence of proprioceptive state-actions pairs is defined as:
\begin{equation}
X_t=\bigl\{(s_{t-M+i},a_{t-M+i})\bigr\}_{i=1}^{M}.
\label{eq:history}
\end{equation}
Each state-action pair is concatenated and projected to a $d$-dimensional history token using a shared linear embedding, with a learned positional embedding added to retain time order. The current terrain latent $z_t$ is independently projected into the same feature space and appended to the history sequence as a terrain token. The resulting embeddings are

\begin{equation}
e_{t,i}
=\operatorname{Embedding}_{sa}\!\left([s_{t-M+i},a_{t-M+i}]\right)+p_i,
\label{eq:aqpwm-embedding}
\end{equation}

\begin{equation}
e_t^{z}
=\operatorname{Embedding}_{z}(z_t)+p_{M+1},
\label{eq:aqpwm-embedding-2}
\end{equation}
where $i=1,\ldots,M$, $\operatorname{Embedding}_{sa}(\cdot)$ and $\operatorname{Embedding}_{z}(\cdot)$ are learnable linear embeddings, and $p_i$ denotes the positional embedding at position $i$. This yields a $M+1$ sequence containing $M$ history tokens and one terrain token.

The input sequence is processed by the causal Transformer encoder with two blocks, each comprising masked multi-head self-attention and a position-wise feed-forward network, with layer normalization and residual connections. The causal mask prevents each token from attending to later tokens in the sequence. Each history token thus aggregates state-action information up to its corresponding time step, while the final terrain token aggregates the entire history together with the local terrain representation. Then the encoder outputs a context representation $E_t\in\mathbb{R}^{(M+1)\times d}$ for the action-query decoder.

In the action-query decoder, we extra use the embedding of the current action $a_t$ as a query token. This produces an action-conditioned representation and enables the current action to directly influence the weighting of contextual features. The current action $a_t$ is embedded to a $d$-dimensional query token through a separate linear embedding and a learned positional embedding, giving
\begin{equation}
e_t^{a}=\operatorname{Embedding}_{a}(a_t)+p_1^{a},
\label{eq:aqpwm-action-embedding}
\end{equation}
where $\operatorname{Embedding}_{a}:\mathbb{R}^{u}\rightarrow\mathbb{R}^{d}$ is a learnable linear embedding and $p_1^{a}\in\mathbb{R}^{d}$ is the positional embedding for the single action query. The token $e_t^{a}$ serves as the input to the action-query decoder, which accesses the encoder context $E_t$ through cross-attention. For a single cross-attention head, the attention operation is
\begin{equation}
\operatorname{Attn}(Q_t,K_t,V_t)
=
\operatorname{softmax}\!\left(
\frac{Q_tK_t^{\top}}{\sqrt{d_k}}
\right)V_t,
\label{eq:aqpwm-cross-attention}
\end{equation}
where $Q_t$ is the action query projected from the action embedding. $K_t$ and $V_t$ are the keys and values projected from the encoder context $E_t$. $d_k$ denotes the key's dimension. The attention weights are determined by the compatibility between the action query and the contextual keys, yielding an action-conditioned combination of motion history and terrain information. Multiple heads perform this operation in different feature subspaces, and their outputs are combined and further processed by the decoder to obtain a representation for the prediction of the next state.

Moreover, a multilayer perceptron maps this representation to three predictions, giving the overall model
\begin{equation}
(\bar s_{t+1},c'_{t+1},z'_{t+1})
=f_{\phi}(X_t,z_t,a_t),
\label{eq:aqwm}
\end{equation}
where $f_{\phi}$ denotes AQPWM parameterized by $\phi$, $\bar s_{t+1}$ is the initial prediction of the next state, $c'_{t+1}$ is the predicted foot contacts, and $z'_{t+1}$ is the predicted terrain latent at the next time step. These outputs jointly describe the robot's motion and local contact conditions. 

Finally, the AQPWM is trained by jointly supervising its three outputs with the following loss:
\begin{equation}
\begin{aligned}
\mathcal{L}_{\mathrm{aqpwm}}
&=
\lambda_s\,\lVert s_{t+1}-\bar s_{t+1}\rVert_2^2
+\lambda_c\,\ell_{\mathrm{BCE}}(c'_{t+1},c_{t+1})\\
&\quad
+\lambda_z\,\lVert z_{t+1}-z'_{t+1}\rVert_2^2,
\end{aligned}
\label{eq:aqwm-loss}
\end{equation}
where $\ell_{\mathrm{BCE}}$ denotes binary cross-entropy with logits. And $\lambda_s$, $\lambda_c$, and $\lambda_z$ are the corresponding weights for initial state prediction, the predicted contacts, and the next terrain latent, respectively. The reference state $s_{t+1}$ and contact labels $c_{t+1}$ are recorded in the physics simulator, while $z_{t+1}$ is obtained from $h_{t+1}$ using the frozen VAE-based terrain encoder. WMLC will then correct the initial state prediction using the predicted contacts and terrain latent as conditioning information. In addition, the predicted terrain latent also serves as the terrain input for the future rollout.

\subsection{World Model Local Corrector}
\label{sec:transition}
Our preliminary experiments show that AQPWM provides accurate predictions of foot contacts and terrain latents, whereas its state predictions exhibit larger errors around contact transitions, particularly in joint velocities. As discussed in the Introduction and illustrated in Fig.~\ref{fig:terrain_contact}, terrain geometry affects foot contact timing, and the associated impacts introduce rapid velocity changes that are difficult to capture through direct state regression. These observations motivate using the predicted foot contacts and terrain latent as conditioning information to refine the initial state prediction.

Specifically, the predicted foot contacts indicate which feet are expected to contact the terrain, while the predicted terrain latent represents the local geometry associated with the next state. Together, they provide information about the contact constraints that the predicted robot state should satisfy. WMLC uses this information to learn a projection-based correction that corrects the initial state prediction to improve consistency with these constraints and be closer to the observed next state. The details are presented as follows:

Let ${\Gamma}_t=[s_t,a_t,\bar s_{t+1},
c'_{t+1},z_t,z'_{t+1}]$ denote the input of WMLC, and $g_\omega$ denote the WMLC policy parameterized by $\omega$. The corrected state prediction is given by $\hat s_{t+1}=g_\omega(\Gamma_t)$. 

To formulate the correction objective, let $\mathcal C$ denote the corresponding set of robot states consistent with the given terrain geometry and contact conditions. 
The correction should both move the prediction toward $\mathcal C$ and reduce the remaining error within this set. To describe these two requirements, we consider the projection of the state prediction as follows:
\begin{equation}
s_{t+1}^{\mathrm{proj}}(\Gamma_t, \hat s_{t+1})=\underset{s_{\mathcal C}\in\mathcal C}{\arg\min}\;\|\hat s_{t+1}-s_{\mathcal C}\|_2^2.
\label{eq:project}
\end{equation}
The projected state $s_{t+1}^{\mathrm{proj}}$ is then further corrected within $\mathcal C$ toward the true state $s_{t+1}$. This idealized process tries to address both consistency with contact constraints and the remaining prediction error of the next state. The ideal correction-based training loss for $g_{\omega}$ can be:
\begin{equation}
\mathcal L^{\mathrm{ideal}}_{col}=
\|\hat s_{t+1}-s_{t+1}^{\mathrm{proj}}\|_2^2+\|s_{t+1}^{\mathrm{proj}}-s_{t+1}\|_2^2.
\label{eq:ideal_correction_loss}
\end{equation}

However, explicitly representing $\mathcal C$ and computing the corresponding projection in \eqref{eq:project} can be difficult since the set $\mathcal C$ can be strongly nonconvex. We therefore consider a local approximation to obtain a tractable training objective. For a given transition, suppose that the reference state $s_{t+1}$ lies on a smooth local branch of $\mathcal C$. Let $\mathcal A_{t+1}$ denote its affine tangent space at $s_{t+1}$. Thus, $s_{t+1}\in\mathcal A_{t+1}$, and $\mathcal A_{t+1}$
provides a local linear approximation of $\mathcal C$.

Denoting the projection of $\hat s_{t+1}$ onto $\mathcal A_{t+1}$ by $\hat s_{t+1}^{\mathrm{proj}}$, thus,
\begin{equation}
\hat s_{t+1}^{\mathrm{proj}}=\underset{s_{\mathcal A}\in\mathcal A_{t+1}}{\arg\min}\;\|\hat s_{t+1}-s_{\mathcal A}\|_2^2.
\label{eq:tangent_projection}
\end{equation}
Since $s_{t+1}\in\mathcal A_{t+1}$, the projection displacement vector $\hat s_{t+1}-\hat s_{t+1}^{\mathrm{proj}}$
is orthogonal to the vector $\hat s_{t+1}^{\mathrm{proj}}-s_{t+1}$, i.e.,
\begin{equation}
\left\langle
\hat s_{t+1}-\hat s_{t+1}^{\mathrm{proj}},
\hat s_{t+1}^{\mathrm{proj}}-s_{t+1}
\right\rangle=0.
\label{eq:projection_orthogonality}
\end{equation}

Replacing $\mathcal C$ with its affine tangent approximation
in \eqref{eq:ideal_correction_loss} yields its local surrogate as follows:
\begin{equation}
\begin{aligned}
\mathcal L_{\mathrm{wmlc}}
&=
\|\hat s_{t+1}-\hat s_{t+1}^{\mathrm{proj}}\|_2^2+
\|\hat s_{t+1}^{\mathrm{proj}}-s_{t+1}\|_2^2\\
&=
\|(\hat s_{t+1}-\hat s_{t+1}^{\mathrm{proj}})
+(\hat s_{t+1}^{\mathrm{proj}}-s_{t+1})\|_2^2\\
&=
\|\hat s_{t+1}-s_{t+1}\|_2^2.
\end{aligned}
\label{eq:final_wmlc_loss}
\end{equation}

This local approximation provides a geometric interpretation of the supervised correction loss, without requiring explicit construction of $\mathcal C$ or computation of its projection.
Thus, under this local approximation, the intermediate projection point can be eliminated, and the two correction objectives are jointly represented by the loss in \eqref{eq:final_wmlc_loss}. Using this loss, WMLC learns the correction conditioned on $\Gamma_t$, with the true next states providing supervision. Finally, the overall training loss combines the AQPWM loss with the corrected-state prediction loss:
\begin{equation}
\mathcal{L}_{\mathrm{total}}=
\mathcal{L}_{\mathrm{aqpwm}}+
\mathcal{L}_{\mathrm{wmlc}},
\label{eq:total}
\end{equation}
through the stop-gradient operation, the $\mathcal{L}_{\mathrm{wmlc}}$ updates only WMLC, while AQPWM is optimized using $\mathcal L_{\mathrm{AQPWM}}$.

All in all, the VAE is trained by minimizing $\mathcal{L}_{\mathrm{VAE}}$ on the offline dataset and is then frozen. AQPWM and the WMLC are trained on transitions collected by physics-simulator interaction, and the parameters of $f_{\phi}$ and $g_{\omega}$ are updated by minimizing $\mathcal{L}_{\mathrm{total}}$. Algorithm~\ref{alg:wm} summarizes the procedure. The trained MT-RWM is then employed as the neural simulator for the policy optimization in section~\ref{sec:policy-training}.

\begin{algorithm}[tb]
\caption{MT-RWM Training}
\label{alg:wm}
\begin{algorithmic}[1]
\STATE {\bfseries Input:} Offline dataset for terrain geometry $\mathcal{D}_{\mathrm{off}}$
\STATE {\bfseries Initialize:} VAE $\psi$, AQPWM $f_{\phi}$, WMLC $g_{\omega}$, replay buffer $\mathcal{D}$, PPO Policy $\pi$
\STATE Train $\psi$ by minimizing $\mathcal{L}_{\mathrm{VAE}}$ on $\mathcal{D}_{\mathrm{off}}$ //\eqref{eq:vae}
\STATE Freeze the VAE
\FOR{each iteration}
    \STATE Collect $(s_t,a_t,c_t,h_t,z_t)$ into $\mathcal{D}$ by physics-simulator interaction, with $z_t$ from the frozen VAE
    \STATE Update $f_{\phi}$ and $g_{\omega}$ by minimizing $\mathcal{L}_{\mathrm{total}}$ on $\mathcal{D}$ //\eqref{eq:total}
    \STATE Update $\pi$ using PPO
\ENDFOR
\end{algorithmic}
\end{algorithm}

\section{World-Model-Based Policy Training}
\label{sec:policy-training}
This section proposes a world model-based training framework to train proprioceptive locomotion policies by integrating MT-RWM, PPO and the teacher-student framework. The MT-RWM is employed as a neural simulator for both the teacher and student policy training process. Section~\ref{sec:teacher_policy} trains a PPO-based teacher policy using proprioceptive observations and privileged information, with model-generated rollouts replacing most physics-simulator interactions. Section~\ref{sec:student_policy} then distills the teacher into a proprioceptive student policy using MT-RWM as the sole simulator.

\subsection{World Model Integrated Teacher Policy Training}
\label{sec:teacher_policy}
Inspired by MBPO and RWM~\cite{li2025robotic}, we train the teacher policy $\pi_{\mathrm{tea}}$ using PPO, with MT-RWM serving as a neural simulator. The training process uses both model-generated trajectories from MT-RWM and a limited amount of physics-simulator data. The latter also provides the initial histories for MT-RWM-based rollouts, from which, MT-RWM rolls forward for $T$ steps, following the autoregressive prediction loop of Section~\ref{sec:rwm}, and generates the imagined trajectories. The PPO rollout buffer $\mathcal D$ contains both physics-simulator and imagined trajectories collected
under the current teacher policy. Using minibatches from $\mathcal D$, $\pi_{\mathrm{tea}}$ is updated with PPO. Moreover, the $\pi_{\mathrm{tea}}$ receives a proprioceptive observation $o_t\in\mathbb R^x$ together with the privileged terrain latent $z_t$, allowing its actions to depend on local terrain geometry. During a model rollout, the $\pi_{\mathrm{tea}}$ samples an action at step $k$ according to
\begin{equation}
a'_{t+k}
\sim
\pi_{\mathrm{tea}}\!\left(
\cdot\mid[o'_{t+k},z'_{t+k}]
\right),
\label{eq:imagined-teacher-action}
\end{equation}
where $o'_{t+k}$ and $z'_{t+k}$ denote the proprioceptive observation and terrain latent along the world model-generated trajectory. At initialization, both are obtained from the sampled physics-simulator history. Given the selected action, MT-RWM predicts $(\hat s_{t+k+1},c'_{t+k+1},z'_{t+k+1})$. Moreover, rewards for model-generated transitions are computed from the states predicted by MT-RWM. The collected physics-simulator transitions are also used to update $f_\phi$ and $g_\omega$ by minimizing $\mathcal L_{\mathrm{total}}$. This allows MT-RWM to adapt to the state distribution induced by the teacher policy.

The teacher policy $\pi_{\mathrm{tea}}$ is optimized using PPO on trajectories collected from both the physics simulator and MT-RWM. Specifically, PPO updates the teacher policy by maximizing the clipped surrogate objective
\begin{equation}
\mathcal{J}_{\mathrm{tea}}^{\mathrm{clip}}
=
\mathbb{E}_{t\sim\mathcal{D}}
\left[
\min
\left(
\rho_t\hat{A}_t,\,
\operatorname{clip}(\rho_t,1-\eta,1+\eta)\hat{A}_t
\right)
\right],
\label{eq:ppo}
\end{equation}
where $\hat A_t$ is the advantage estimate computed from the rewards and critic predictions, and $\eta$ is the clipping parameter. For a sample from either data source, let $o_t$, $z_t$, and $a_t$ denote the proprioceptive observation, terrain latent, and action, respectively. The probability ratio is
\begin{equation}
\rho_t
=
\frac{
\pi_{\mathrm{tea}}(a_t\mid[o_t,z_t])
}{
\pi_{\mathrm{tea}}^{\mathrm{old}}(a_t\mid[o_t,z_t])
},
\label{eq:ppo-ratio}
\end{equation}
where $\pi_{\mathrm{tea}}^{\mathrm{old}}$ denotes the policy used to collect both the physics-simulator and model-generated trajectories in the current rollout buffer. Repeating this training procedure yields a terrain-aware teacher policy, which subsequently supervises student policy training in Section~\ref{sec:student_policy}.

\subsection{World Model-Based Student Policy Training}
\label{sec:student_policy}
The teacher policy uses the privileged terrain latent information that is unavailable to the proprioceptive controller at deployment. We therefore distill the teacher into a student policy $\pi_{\mathrm{stu}}$ that selects actions from proprioceptive observations alone. During the student policy training process, the MT-RWM obtained in section~\ref{sec:teacher_policy} serves as the sole simulator without additional interactions with the physics simulator. The teacher policy and all components of MT-RWM remain frozen. At each trajectory, the student interacts with MT-RWM for $T$ steps, sampling actions according to
\begin{equation}
a'_{t+k}
\sim
\pi_{\mathrm{stu}}\!\left(
\cdot\mid o'_{t+k}
\right),
\label{eq:imagined-student-action}
\end{equation}
where $o'_{t+k}$ is the proprioceptive observation along the model-generated trajectory. The student action drives the next MT-RWM transition, and the imagined state is used to construct the next observation.

At each imagined state, the frozen teacher policy receives the same proprioceptive observation together with the predicted terrain latent $z'_{t+k}$ and provides the action supervision for the $\pi_{\mathrm{stu}}$. The $\pi_{\mathrm{stu}}$ is then trained by minimizing
\begin{equation}
\mathcal{L}_{\mathrm{stu}}=
\mathbb{E}_{k}\left[
\left\lVert
\pi_{\mathrm{stu}}(o'_{t+k})-
\pi_{\mathrm{tea}}([o'_{t+k},z'_{t+k}])
\right\rVert_2^2
\right],
\label{eq:dist}
\end{equation}
where the expectation is taken over steps of the imagined trajectories. The teacher actions serve as fixed supervision targets, and only the student policy's parameters are updated. 

Distillation is therefore performed on the state distribution induced by the student policy in MT-RWM. The resulting student policy is deployed using proprioceptive observations alone. Overall, the proposed world model-based teacher-student policy training framework can be seen in Fig.~\ref{fig:framework}.

\section{Experiments}
\label{sec:experiments}
We evaluate MT-RWM on quadruped velocity tracking tasks using the Unitree Go2 in simulation and real-world experiments. 
And we conduct simulation experiments using the Isaac-Velocity-Rough-Unitree-Go2-v0 task in Isaac Lab, which evaluates velocity-command tracking on rough terrain. Section~\ref{sec:exp-settings} describes experimental setup, baselines, and ablation variants. In section~\ref{sec:exp-wm}, we evaluate world-model prediction accuracy and examine the contribution of each component through ablation studies. Section~\ref{sec:exp-policy} evaluates the world model-based policy learning performance under the same physics-simulator interaction budget. Finally, Section~\ref{sec:exp-real} evaluates forward-velocity tracking on the physical robot across diverse terrains, including long-distance traversal across varying terrains.

\subsection{Experiment and Training Settings}
\label{sec:exp-settings}
Simulation training and evaluation are conducted using Isaac Sim 4.5 and Isaac Lab 2.1.0 on an NVIDIA GeForce RTX 4090D. Each experiment is repeated with three random seeds, and results are reported as the mean $\pm$ standard deviation. Table~\ref{tab:net_params} summarizes the network architectures of the VAE, AQPWM, WMLC, and the policy and value networks. And all of the algorithms use the same policy and value network architectures.
Moreover, the world-model training runs for $5000$ iterations, with minibatches of sequences sampled from the replay buffer. Table~\ref{tab:train_params} lists the hyperparameter settings for world-model training. During the policy training process, for the teacher policy, all methods using a learned world model as a neural simulator are trained with 4 million physics-simulator interactions, while the student policy distillation uses $1000$ iterations. In addition, the learned policy is evaluated against the number of physics-simulator steps collected during policy optimization. And policy rewards are evaluated over $128$ parallel environments for each of the three random seeds and reported as the mean $\pm$ standard deviation.

\begin{table}[tb]
\centering
\caption{Network architectures.}
\label{tab:net_params}
\footnotesize
\setlength{\tabcolsep}{3pt}
\renewcommand{\arraystretch}{1.1}
\resizebox{\columnwidth}{!}{
\begin{tabular}{@{}lp{\dimexpr\columnwidth-8em\relax}@{}}
\toprule
Network & Configuration \\
\midrule
VAE
& CNN; input: $11\times17$;
channels: $(32,64,128)$;
hidden dimension: $512$;
latent dimensions: $6$. \\
\midrule
AQPWM / WMLC
& Transformer; embedding dimension: $128$;
attention heads: $8$;
encoder/decoder layers: $2/2$;
feed-forward dimension: $1024$;
prediction-head hidden dimension: $128$.\\
\midrule
PPO Policy / Value
& MLP; hidden dimensions: $(512,256,128)$. \\
\bottomrule
\end{tabular}}
\end{table}

\begin{table}[tb]
\centering
\caption{Parameters Setup.}
\label{tab:train_params}
\begin{tabular}{lcc}
\toprule
Parameter & Symbol & Value \\
\midrule
Step time (s) & --- & 0.02 \\
Learning rate & --- & $1\times 10^{-3}$ \\
Weight decay & --- & 0 \\
Batch size & --- & 5000 \\
KL regularization coefficient & $\beta$ & 0.001\\
Corresponding weights in AQPWM & $\lambda_s$/$\lambda_c$/$\lambda_z$ & 1/1/1 \\
History horizon & $M$ & 8 \\
Forecast horizon & $N$ & 1 \\
Proprioceptive state dimension & $b$ & 45 \\
Action dimension & $u$ & 12 \\
Proprioceptive observation dimension & $x$ & 48 \\
Terrain geometry rows & $v$ & 11 \\
Terrain geometry columns & $w$ & 17 \\
Terrain latent dimension & $\ell$ & 6 \\
\bottomrule
\end{tabular}
\end{table}

\subsubsection{Environments}
\label{sec:exp-env}
The simulated task is the Isaac-Velocity-Rough-Unitree-Go2-v0 task for the Unitree Go2 in Isaac Lab. The terrain comprises randomly generated rough surfaces, boxes, slopes, and steps, producing contact conditions that vary with local elevation. To ensure a consistent basis for policy comparison, all methods use the same terrain curriculum, fixed at medium difficulty. During teacher policy training, PPO collects rollouts from $2088$ parallel physics-simulator environments, while MT-RWM and RWM each collect experience from $40$ physics-simulator environments and generate $2048$ model-based imagined rollouts in parallel. For further details of the reward functions and policy observations, we refer readers to the official Isaac Lab task configurations (\url{https://github.com/isaac-sim/IsaacLab/tree/v2.1.0/source/isaaclab_tasks}),

\subsubsection{Real-World Experiments}
\begin{figure}[tb]
\centering
\includegraphics[width=0.8\columnwidth]{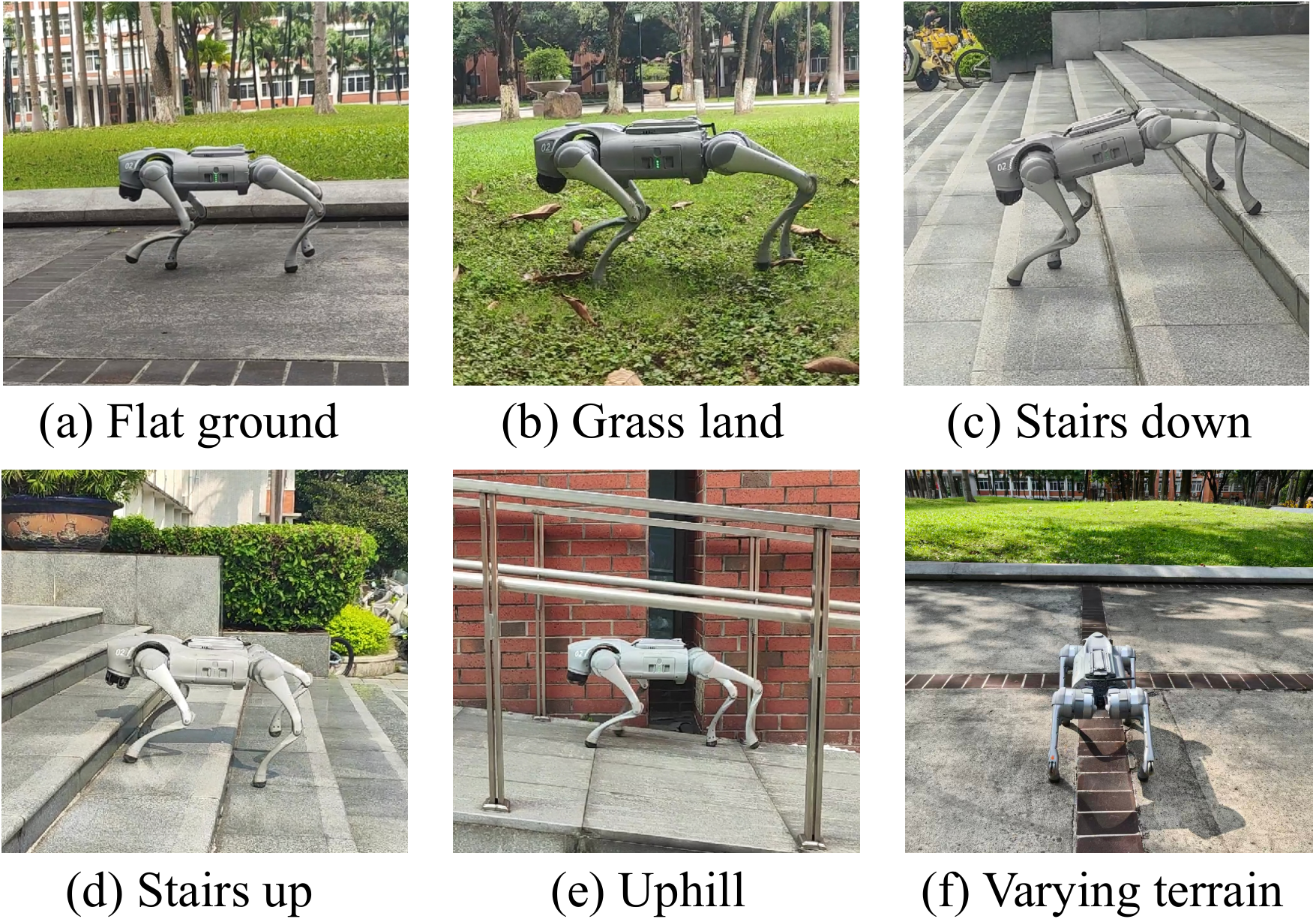}
\caption{Real-world terrains.}
\label{fig:real_terrains}
\end{figure}
Real-world experiments are conducted outdoors using the Unitree Go2 in six scenarios: flat ground, grass, stairs down, stairs up, uphill, and long-distance traversal across varying terrains. The six scenarios are shown in Fig.~\ref{fig:real_terrains}. The long-distance route starts on flat ground, crosses a step with a height of $18\,\mathrm{cm}$, and continues over a grassy uphill followed by a grassy downhill. Flat-ground and grass tests include straight walking, S-curve walking, circling, and variable-velocity walking. Straight walking uses a forward velocity command of $0.4\,\mathrm{m/s}$, while stair down uses $0.3\,\mathrm{m/s}$. In variable-velocity walking, the forward command increases from $0.3$ to $0.6\,\mathrm{m/s}$. For the long-distance traversal, a constant forward-velocity command is maintained throughout the route.

\subsubsection{Baseline Algorithm}
\label{sec:exp-baseline}
To evaluate world-model prediction accuracy, we compare MT-RWM with RWM~\cite{li2025robotic} and the RSSM used in DreamerV3~\cite{hafner2025mastering}. 
For policy evaluation, we compare the policy learned using our MT-RWM-based training framework with the RWM-based policy, the RSSM-based policy which is trained with the same policy training framework as MT-RWM, and the TD-MPC2~\cite{ICLR2024_cf73d57b}.
We also include PPO~\cite{schulman2017proximalpolicyoptimizationalgorithms} policies trained using 4 million and 200 million physics-simulator interactions, denoted as PPO-4M and PPO-200M, respectively.

\subsubsection{Ablation Algorithm}
\label{sec:exp-ablation}
We choose the following five ablation variants of MT-RWM:
\begin{itemize}
    \item MT-RWM (w/o WMLC): removing the WMLC.
    \item MT-RWM (w/o Action Query Decoder): removing the action-query decoder from AQPWM.
    \item MT-RWM (w/o terrain geometry): predicting with only proprioceptive state.
    \item MT-RWM (raw terrain geometry): using the raw $v \times w$ terrain geometry as the terrain input.
    \item Transformer (encoder-only): : removing WMLC and the action-query decoder from AQPWM.
\end{itemize}

\subsection{World Model Accuracy}
\label{sec:exp-wm}
\begin{figure}[tb]
\centering
\includegraphics[width=1.0\columnwidth]{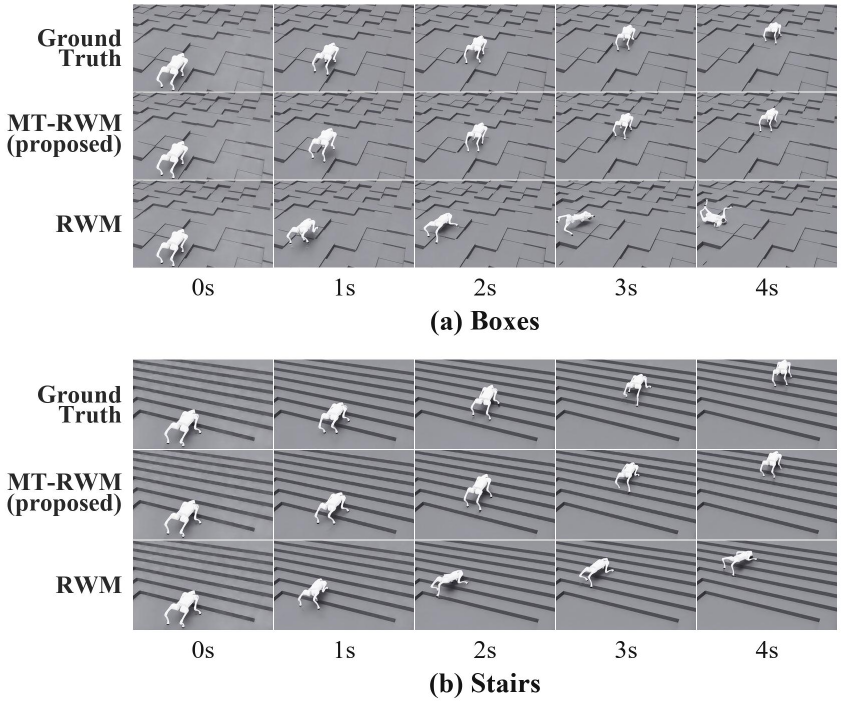}
\caption{Trajectory predictions over the next $4$ seconds using world models.}
\label{fig:wm_traj_compare}
\end{figure}

After world-model pretraining, prediction accuracy is
evaluated by summing the squared errors over the state
dimensions and averaging over transitions:

Table~\ref{tab:wm_state_loss} reports the sum of squared errors (SSE) across the robot's proprioceptive state dimensions for each world model, averaged over the evaluated transitions, i.e.,
\begin{equation}
\mathcal L_{\mathrm{state}}
=
\frac{1}{K}
\sum_{j=1}^{K}
\sum_{i=1}^{b}
\left(
\hat s_{t+1,i}^{(j)}
-
s_{t+1,i}^{(j)}
\right)^2,
\label{eq:state-loss}
\end{equation}
where $b=45$ is the state dimension, $K$ is the number of evaluated transitions, and $i$ and $j$ index the state dimensions and transitions, respectively. $s_{t+1,i}^{(j)}$ and $\hat s_{t+1,i}^{(j)}$ denote the observed and predicted next-state components.
According to Table~\ref{tab:wm_state_loss}, MT-RWM achieves the lowest loss compared with RWM and RSSM. Fig.~\ref{fig:wm_traj_compare} compares predicted and ground-truth trajectories over a $4$s interval on two terrains. MT-RWM closely follows the ground-truth forward motion and body posture in both cases. In contrast, RWM shows substantial posture deviations, including an overturned configuration in its prediction on box terrain. These results are consistent with the lower state-prediction error of MT-RWM reported in Table~\ref{tab:wm_state_loss}.

The ablation results further demonstrate the contribution of each component. Removing WMLC increases the loss to $0.808\pm0.015$, supporting the effectiveness of the learned state correction. Removing the action-query decoder increases the loss to $0.834\pm0.028$, indicating the benefit of using the current action to query the encoded motion history and terrain information. Removing terrain geometry produces the largest increase among the ablations, with a loss of $1.149\pm0.043$, highlighting the importance of local terrain geometry for accurate state prediction. The encoder-only Transformer, which removes WMLC and the action-query decoder from AQPWM, obtains a loss of $1.084\pm0.059$. Its higher loss further supports the effectiveness of the complete MT-RWM architecture.

\begin{table}[tb]
\centering
\caption{State-prediction losses of world models.}
\label{tab:wm_state_loss}
\renewcommand{\arraystretch}{0.7}
\begin{tabular}{lc}
\toprule
\textbf{Method} & \textbf{State loss} \\
\midrule
MT-RWM (proposed) & $\mathbf{0.748 \pm 0.009}$ \\
RWM & $2.058 \pm 0.018$ \\
RSSM (in DreamerV3) & $4.666 \pm 0.154$ \\
\midrule
MT-RWM (w/o WMLC) & $0.808 \pm 0.015$ \\
MT-RWM (w/o Action Query Decoder) & $0.834 \pm 0.028$ \\
MT-RWM (w/o terrain geometry) & $1.149 \pm 0.043$ \\
Transformer (encoder-only) & $1.084 \pm 0.059$ \\
\bottomrule
\end{tabular}
\end{table}

\subsection{World Model-Based Policy Learning (Simulation)}
\label{sec:exp-policy}
\begin{figure}[tb]
\centering
\includegraphics[width=0.7\columnwidth]{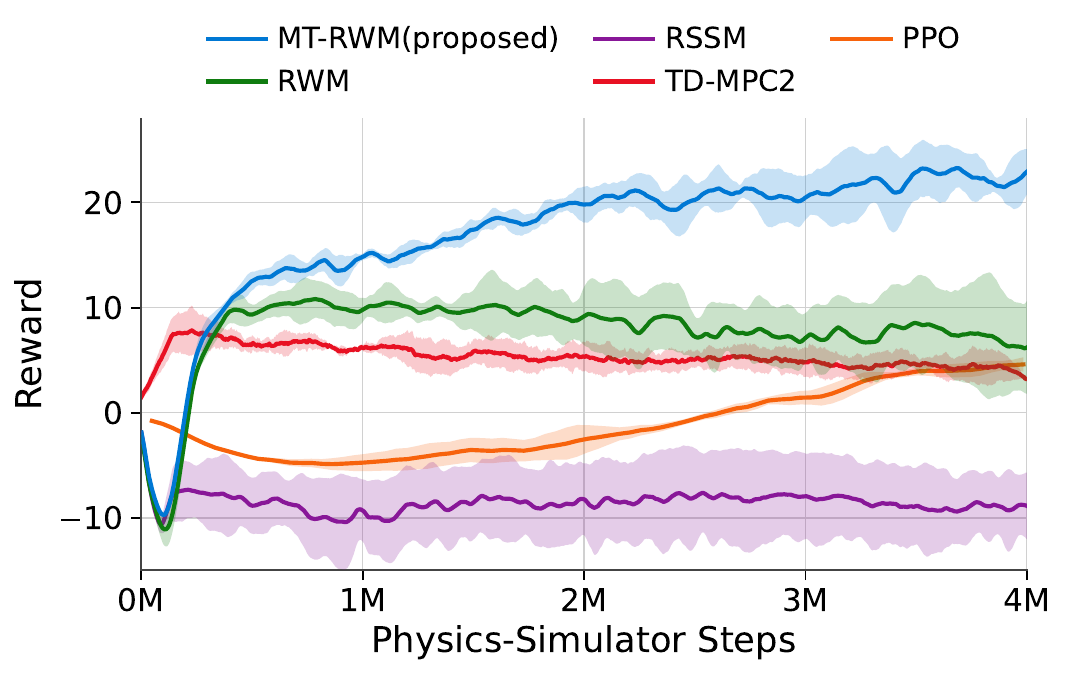}
\caption{Policy learning curves under the same physics-simulator steps budget.}
\label{fig:finetune_model}
\end{figure}

We first compare policy learning under the same budget of $4$M physics-simulator interactions. The reward combines planar linear-velocity tracking, yaw-rate tracking, and regularization terms. Table~\ref{tab:policy_reward} reports the evaluation rewards of the teacher and student policies for each method. All policies are evaluated without observation noise or external disturbances. Results are reported as the mean $\pm$ standard deviation computed across $384$ evaluation environments ($128$ for each of three random seeds). As shown in Fig.~\ref{fig:finetune_model} and Table~\ref{tab:policy_reward}, MT-RWM achieves the highest final reward after $4$M physics-simulator steps, outperforming all evaluated baselines. RWM improves rapidly at the beginning of training but shows little further improvement, while PPO improves more gradually. RSSM-based policy and TD-MPC2 also obtain substantially lower final rewards. These results demonstrate the effectiveness of MT-RWM-based policy training under a limited physics-simulator interaction budget.

\begin{figure}[tb]
\centering
\includegraphics[width=0.7\columnwidth]{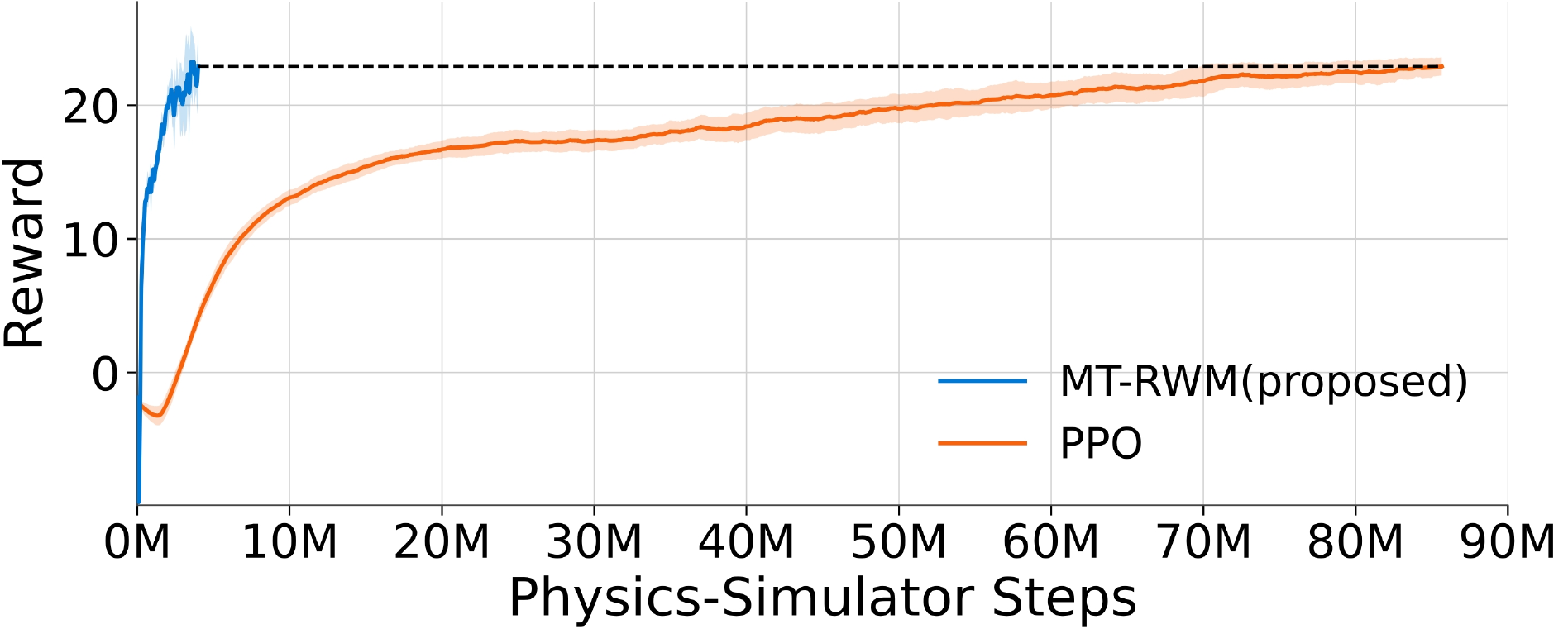}
\caption{Physics-simulator interactions required by MT-RWM-based method and PPO to achieve comparable policy rewards.}
\label{fig:sample_efficiency}
\end{figure}

To further evaluate sample efficiency, we extend PPO training and measure the interactions required to match the reward achieved by MT-RWM at $4$M steps. As shown in Fig.~\ref{fig:sample_efficiency}, PPO reaches a comparable reward after approximately $85$M physics-simulator interactions, requiring about $21$ times as many interactions. This comparison demonstrates that MT-RWM substantially reduces the physics-simulator interactions required to reach this reward level.

\begin{figure}[tb]
\centering
\includegraphics[width=0.8\columnwidth]{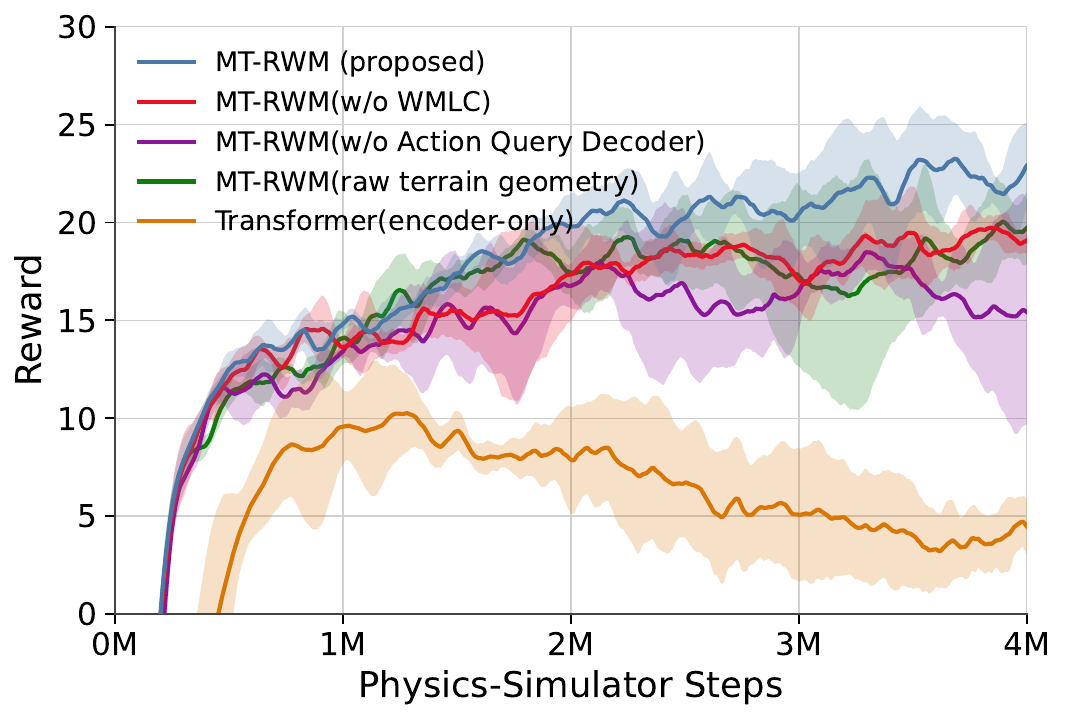}
\caption{Policy learning curves of MT-RWM and its ablation variants.}
\label{fig:finetune_ablation}
\end{figure}

Finally, Fig.~\ref{fig:finetune_ablation} and Table~\ref{tab:policy_reward} compare the ablation variants under the same $4$M interaction budget. Removing WMLC reduces the final teacher policy reward from $+10.13\pm1.66$ to $+8.61\pm1.18$, while removing the action-query decoder reduces it to $+8.29\pm0.40$. Replacing the VAE-based terrain representation with raw terrain geometry yields a reward of $+8.15\pm0.86$. The encoder-only Transformer obtains the lowest teacher policy reward among the ablation variants. These results support the contribution of the VAE encoder, action-query decoder, and WMLC to the world model-based policy learning with MT-RWM.

\begin{table}[tb]
\centering
\caption{Policy reward differences relative to PPO-4M after training with $4$M physics-simulator steps.}
\label{tab:policy_reward}
\renewcommand{\arraystretch}{0.7}
\setlength{\tabcolsep}{3pt}
\resizebox{\columnwidth}{!}{%
\begin{tabular}{lcc}
\toprule
\textbf{Method}
& \begin{tabular}[c]{@{}c@{}}
  \textbf{Teacher Policy}\\\textbf{Reward}
  \end{tabular}
& \begin{tabular}[c]{@{}c@{}}
  \textbf{Student Policy}\\\textbf{Reward}
  \end{tabular} \\
\midrule
MT-RWM (proposed)
& $\mathbf{+10.13 \pm 1.66}$ & $\mathbf{+9.58 \pm 1.23}$ \\
RWM
& $-3.05 \pm 4.66$ & $-2.38 \pm 2.97$ \\
RSSM
& $-9.15 \pm 2.10$ & $-9.04 \pm 2.54$ \\
TD-MPC2
& $-5.37 \pm 1.07$ & $-6.84 \pm 1.26$ \\
PPO-4M
& $0.00 \pm 1.06$ & $0.00 \pm 0.83$ \\
\midrule
MT-RWM (w/o WMLC)
& $+8.61 \pm 1.18$ & $+7.79 \pm 1.03$ \\
MT-RWM (w/o Action Query Decoder)
& $+8.29 \pm 0.40$ & $+7.81 \pm 0.98$ \\
MT-RWM (raw terrain geometry)
& $+8.15 \pm 0.86$ & $+7.34 \pm 1.56$ \\
Transformer (encoder-only)
& $-3.63 \pm 1.86$ & $-1.21 \pm 2.26$ \\
\bottomrule
\end{tabular}%
}
\end{table}

\subsection{Real-World Locomotion}
\label{sec:exp-real}
All methods are evaluated on the Unitree Go2 using the same onboard control system. Joint-position commands are tracked by the onboard PD controller, and base velocity is estimated using the same state estimator. Figure~\ref{fig:real_terrains} shows the five single-terrain test scenarios and the long-distance varying terrain scenario. Table~\ref{tab:real_tracking_error} reports the Mean Absolute Error (MAE) of the forward-velocity tracking errors. An entry is marked as ``failed" if the policy fails to achieve stable locomotion in all three trials of the corresponding test. The PPO-200M baseline is trained with $200$M physics-simulator steps, whereas MT-RWM, RWM, PPO-4M, and TD-MPC2 use $4$M steps. 

\begin{table*}[tb]
\centering
\caption{Velocity-tracking error on the Unitree Go2 (\(\mathrm{m/s}\)).}
\label{tab:real_tracking_error}
\setlength{\tabcolsep}{3.5pt}
\renewcommand{\arraystretch}{0.7}
\begin{tabular}{llccccc}
\toprule
\textbf{Motion mode} & \textbf{Scene} & \textbf{MT-RWM} & \textbf{PPO-200M} &\textbf{ RWM} & \textbf{PPO-4M} & \textbf{TD-MPC2} \\
\midrule
Straight & Flat & $\mathbf{0.064}$ & $0.101$ & $0.262$ & failed & failed \\
 & Grass & $\mathbf{0.077}$ & $0.104$ & $0.339$ & failed & failed \\
 & Stairs up & $\mathbf{0.166}$ & $0.193$ & failed & failed & failed \\
 & Stairs down & $\mathbf{0.074}$ & $0.225$ & failed & failed & failed \\
 & Uphill & $\mathbf{0.061}$ & $0.093$ & failed & failed & failed \\
\midrule
Curve & Flat S-turn & $\mathbf{0.065}$ & $0.106$ & failed & failed & failed \\
 & Grass S-turn & $\mathbf{0.084}$ & $0.154$ & failed & failed & failed \\
 & Flat circle & $\mathbf{0.055}$ & $0.092$ & failed & failed & failed \\
 & Grass circle & $\mathbf{0.076}$ & $0.096$ & failed & failed & failed \\
\midrule
Variable-speed & Flat variable-speed & $\mathbf{0.064}$ & $0.098$ & failed & failed & failed \\
 & Grass variable-speed & $\mathbf{0.117}$ & $0.131$ & $0.340$ & failed & failed \\
\midrule
Terrain switch & Terrain switch & $\mathbf{0.097}$ & $0.346$ & -- & -- & -- \\
\bottomrule
\multicolumn{7}{l}{\footnotesize Note: ``failed" indicates that stable locomotion is not achieved in any of the three trials.} 
\end{tabular}
\end{table*}

\subsubsection{Straight Walking with Constant Velocity Command}
\begin{figure}[tb]
\centering
\includegraphics[width=\columnwidth]{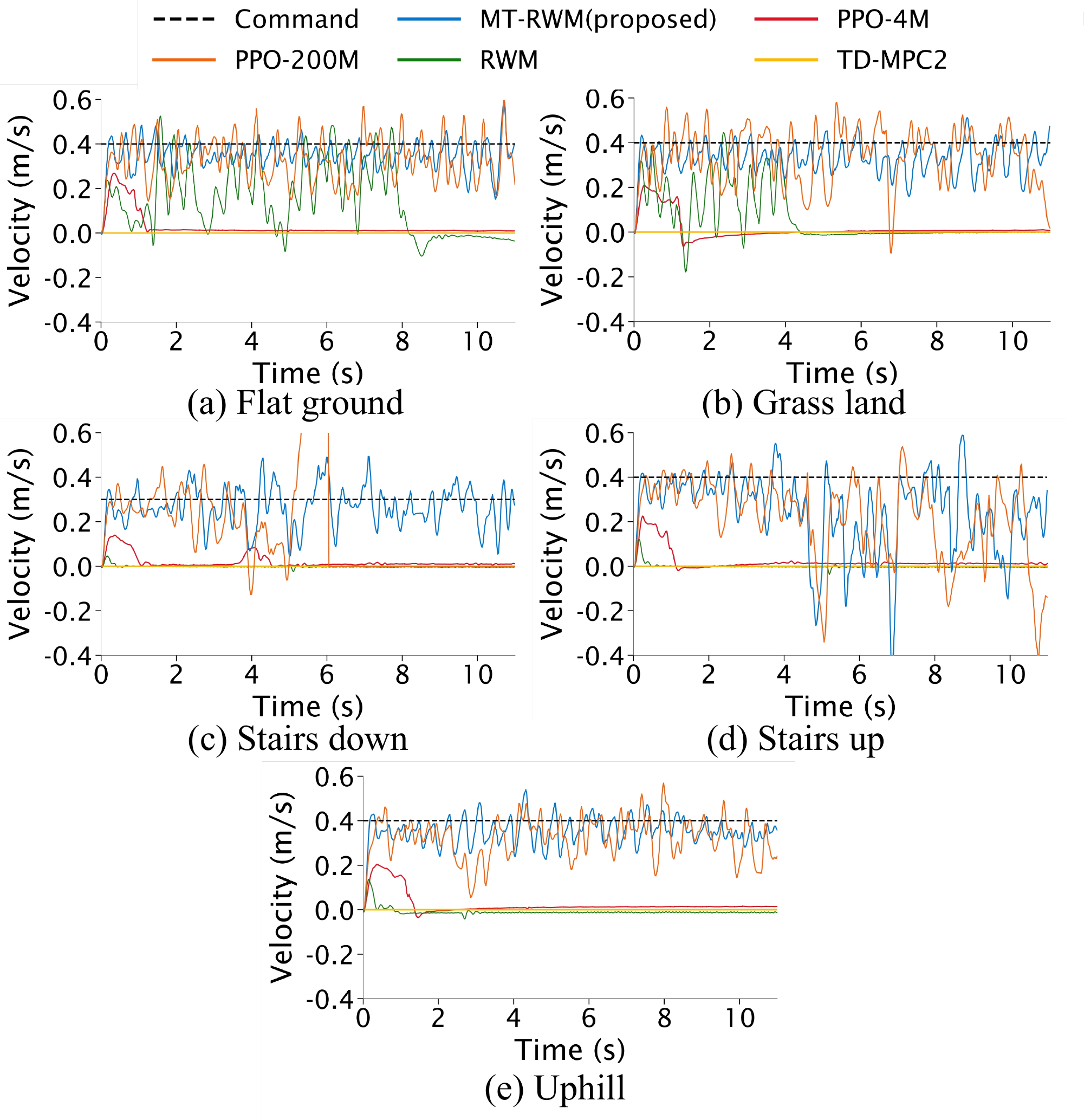}
\setlength{\abovecaptionskip}{-3pt}
\caption{Results of straight walking with constant velocity commands.}
\label{fig:real_straight}
\end{figure}

We first evaluate straight walking with constant forward-velocity commands across five terrains. As shown in Fig.~\ref{fig:real_straight} and Table~\ref{tab:real_tracking_error}, MT-RWM achieves the lowest mean tracking error on every terrain. PPO trained with $200$ million steps maintains locomotion on flat ground, grass, and uphill, but exhibits larger tracking errors on stairs. RWM shows larger errors on flat ground and grass and fails on stairs and uphill. PPO-4M and TD-MPC2 fail on all five terrains.

\subsubsection{Straight Walking with Variable Velocity command}
\begin{figure}[tb]
\centering
\includegraphics[width=\columnwidth]{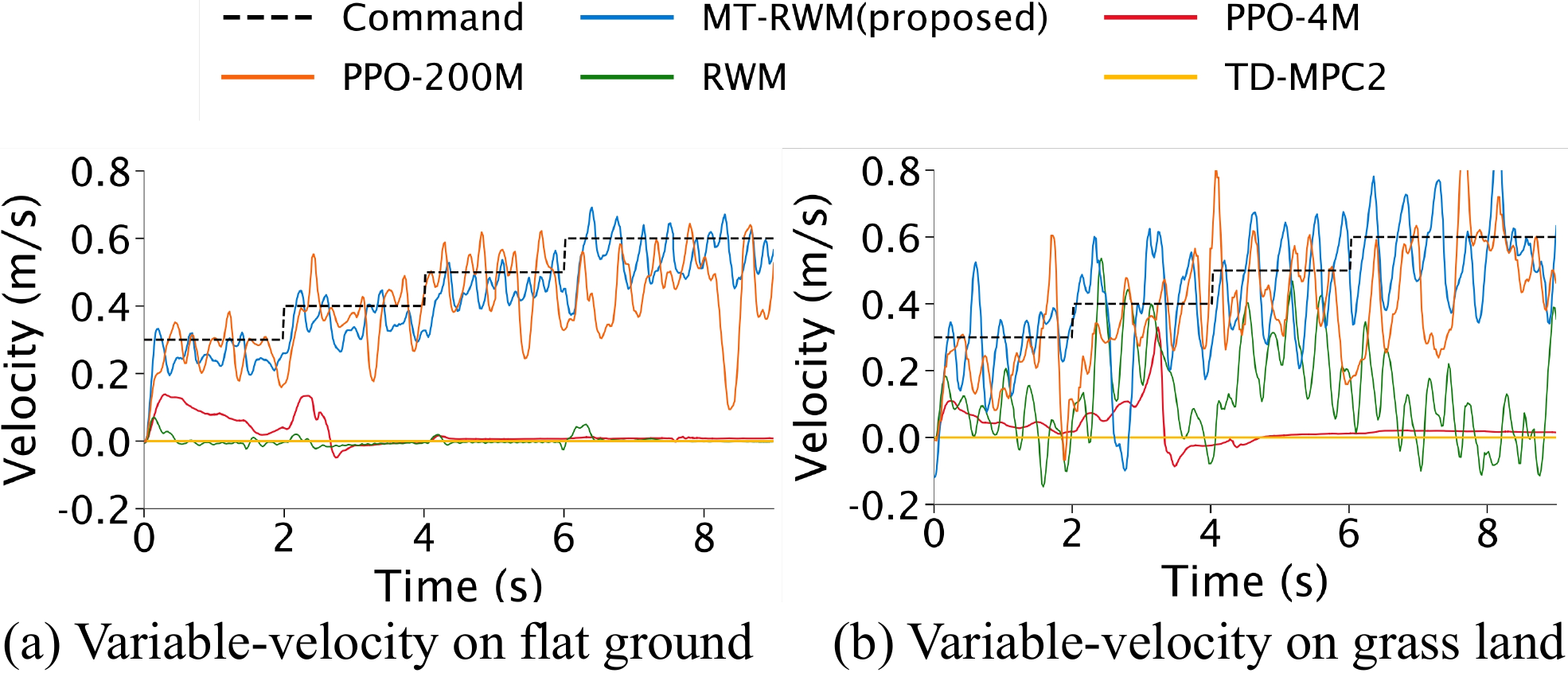}
\setlength{\abovecaptionskip}{-3pt}
\caption{Results of straight walking with variable velocity commands.}
\label{fig:real_varspeed}
\end{figure}

We evaluate tracking under changing velocity commands on flat ground and grass, increasing the forward-velocity command from $0.3\,\mathrm{m/s}$ to $0.6\,\mathrm{m/s}$. Figure~\ref{fig:real_varspeed} shows that MT-RWM tracks these changes with smaller errors than the $200$ million-step PPO baseline. RWM remains near zero velocity on flat ground and exhibits larger velocity fluctuations on grass, while PPO-4M and TD-MPC2 fail on both terrains.

\subsubsection{Curved Walking on a Single Terrain}
\begin{figure}[tb]
\centering
\includegraphics[width=\columnwidth]{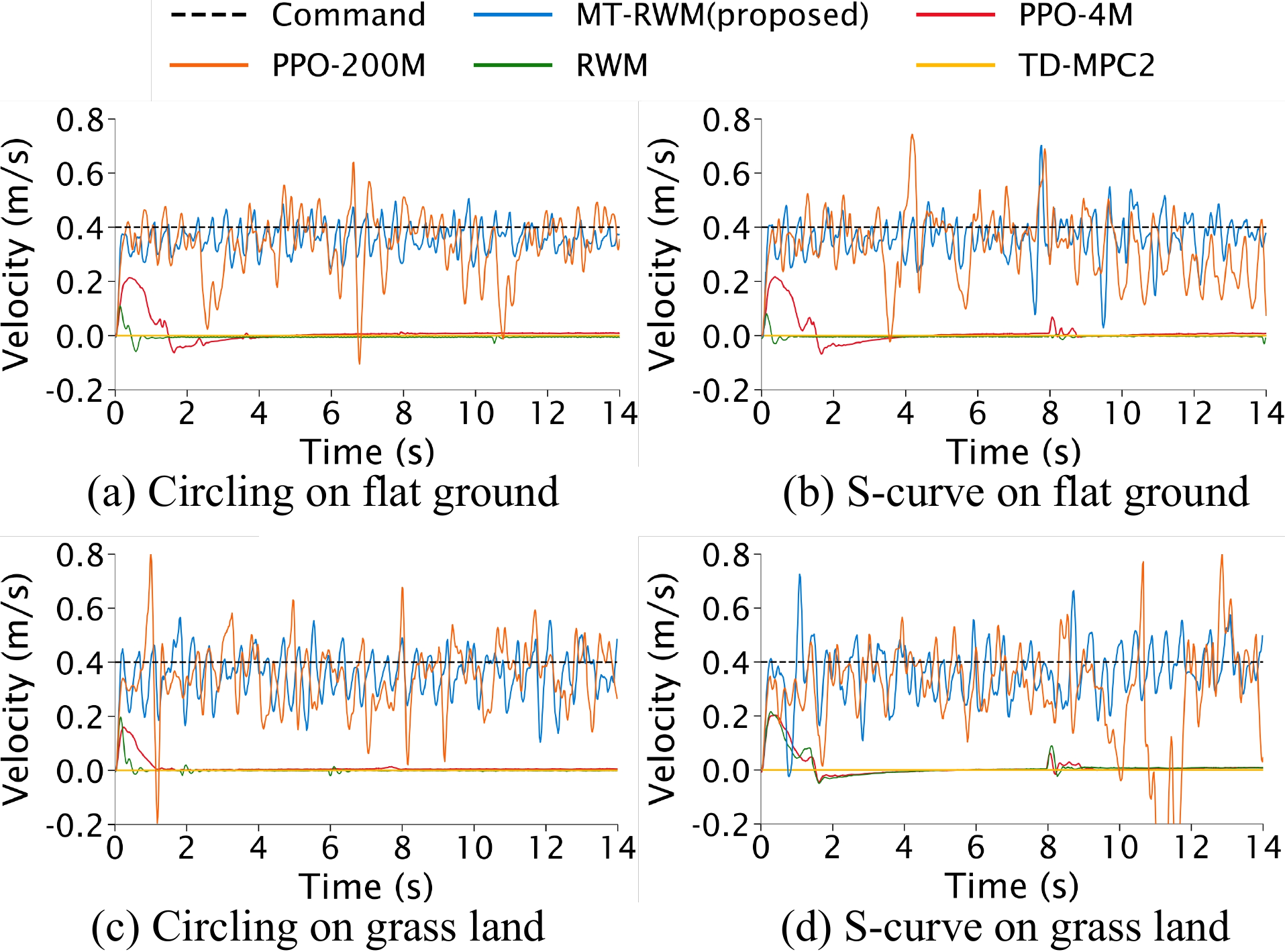}
\setlength{\abovecaptionskip}{-5pt}
\caption{Forward-velocity tracking during S-curve walking and circling.}
\label{fig:real_curve}
\end{figure}

We evaluate S-curve walking and circling on flat ground and grass by applying yaw-rate commands while maintaining a constant forward-velocity command. As shown in Fig.~\ref{fig:real_curve} and Table~\ref{tab:real_tracking_error}, MT-RWM achieves
lower forward-velocity tracking errors than the $200$ million-step PPO baseline on both terrains, while RWM, PPO-4M and TD-MPC2 fail in these tests. These results demonstrate that MT-RWM also supports accurate forward-velocity tracking during heading changes.

\subsubsection{Long Distance Varying Terrain}
\begin{figure}[tb]
\centering
\includegraphics[width=0.8\columnwidth]{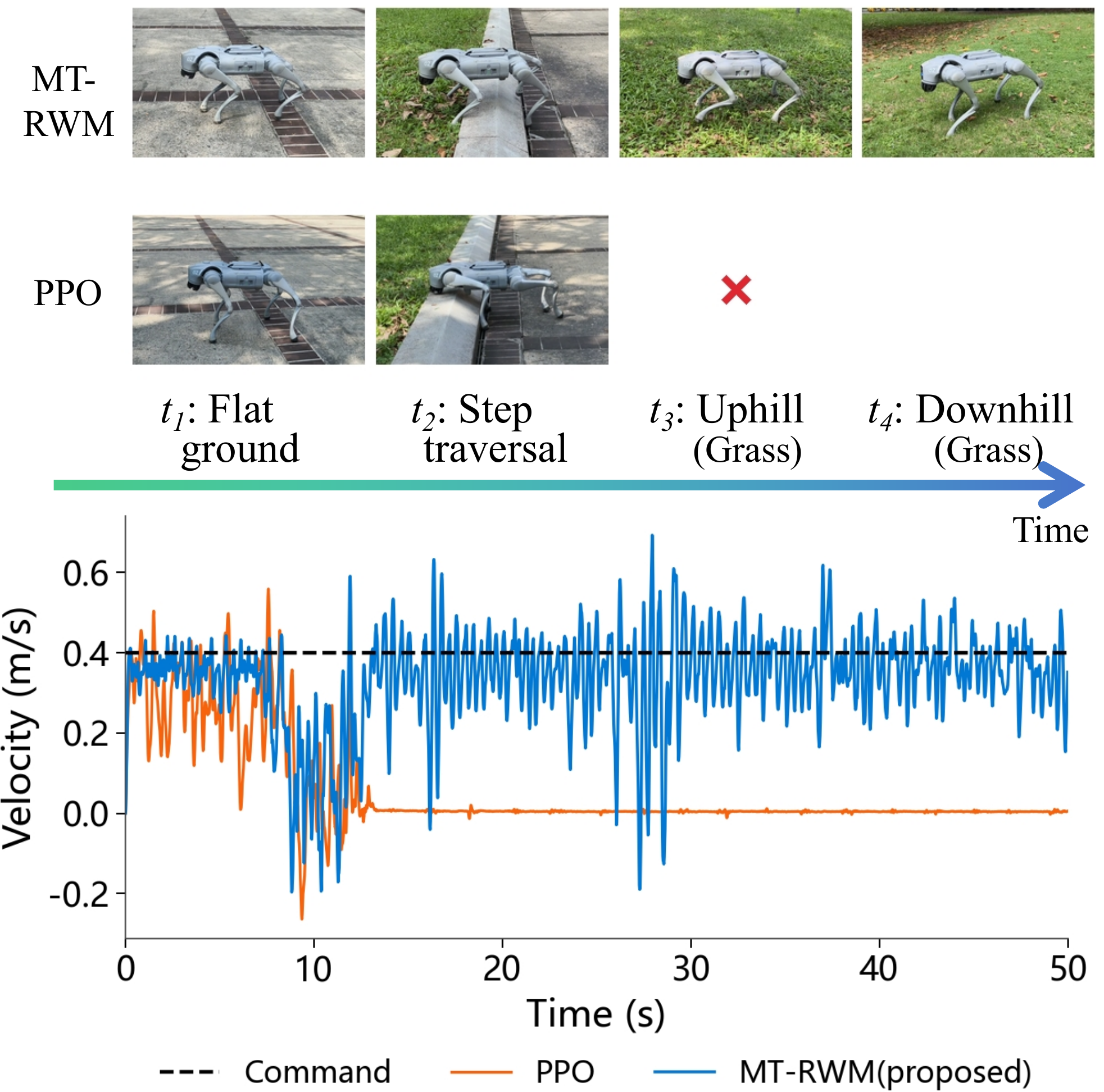}
\caption{Forward-velocity tracking during long-distance traversal across varying terrains.}
\label{fig:real_terrain_switch}
\end{figure}

Finally, we evaluate continuous locomotion across changing terrains. As shown in Fig.~\ref{fig:real_terrain_switch},
PPO trained with $200$ million physics-simulator steps fails to climb the step, and its forward velocity subsequently remains at zero. In contrast, MT-RWM climbs the step, returns to the commanded velocity, and completes the route. This result demonstrates successful traversal across successive terrain changes using a policy trained with only $4$ million
physics-simulator steps. 

\section{Conclusions}
This paper presents MT-RWM and a world-model-based training framework for learning proprioceptive quadrupedal locomotion policies across diverse terrains. MT-RWM combines a VAE-based terrain geometry encoder, AQPWM, and WMLC to improve state-prediction accuracy. WMLC refines the initial state predictions through a learned projection to improve consistency with foot-terrain contact constraints and reduce errors around contact transitions. The training framework integrates MT-RWM with PPO and the teacher-student framework, replacing most physics-simulator interactions with model-generated rollouts to train proprioceptive locomotion policies. 
Simulation results show that MT-RWM achieves the lowest prediction error among the evaluated baselines. Real-world experiments involving walking on flat ground, grass, uphill, walking upstairs and downstairs, and long-distance traversal across varying terrains demonstrate that the resulting proprioceptive policy, trained with only 4 million physics-simulator interactions, achieves lower forward-velocity tracking errors than a PPO baseline trained with 200 million interactions.
Moreover, this study focuses on world modeling of quadrupedal locomotion dynamics. Future work will investigate multimodal perceptual world models and their adaptation to new environments.

\bibliographystyle{IEEEtran}
\bibliography{reference}

@INPROCEEDINGS{ANYmal,
  author={Hutter, Marco and Gehring, Christian and Jud, Dominic and Lauber, Andreas and Bellicoso, C. Dario and Tsounis, Vassilios and Hwangbo, Jemin and Bodie, Karen and Fankhauser, Peter and Bloesch, Michael and Diethelm, Remo and Bachmann, Samuel and Melzer, Amir and Hoepflinger, Mark},
  booktitle={2016 IEEE/RSJ International Conference on Intelligent Robots and Systems (IROS)}, 
  title={ANYmal - a highly mobile and dynamic quadrupedal robot}, 
  year={2016},
 }

@ARTICLE{Neunert,
  author={Neunert, Michael and Stäuble, Markus and Giftthaler, Markus and Bellicoso, Carmine D. and Carius, Jan and Gehring, Christian and Hutter, Marco and Buchli, Jonas},
  journal={IEEE Robotics and Automation Letters}, 
  title={Whole-Body Nonlinear Model Predictive Control Through Contacts for Quadrupeds}, 
  year={2018},
  }

@INPROCEEDINGS{Bellicoso,
  author={Dario Bellicoso, C. and Jenelten, Fabian and Fankhauser, Péter and Gehring, Christian and Hwangbo, Jemin and Hutter, Marco},
  booktitle={2017 IEEE/RSJ International Conference on Intelligent Robots and Systems (IROS)}, 
  title={Dynamic locomotion and whole-body control for quadrupedal robots}, 
  year={2017},
  }

@article{
Lee,
author = {Joonho Lee  and Jemin Hwangbo  and Lorenz Wellhausen  and Vladlen Koltun  and Marco Hutter },
title = {Learning quadrupedal locomotion over challenging terrain},
journal = {Science Robotics},
year = {2020},
}

@article{
Miki,
author = {Takahiro Miki  and Joonho Lee  and Jemin Hwangbo  and Lorenz Wellhausen  and Vladlen Koltun  and Marco Hutter },
title = {Learning robust perceptive locomotion for quadrupedal robots in the wild},
journal = {Science Robotics},
year = {2022},
}

@ARTICLE{Jenelten,
  author={Jenelten, Fabian and Miki, Takahiro and Vijayan, Aravind E and Bjelonic, Marko and Hutter, Marco},
  journal={IEEE Robotics and Automation Letters}, 
  title={Perceptive Locomotion in Rough Terrain $-$ Online Foothold Optimization}, 
  year={2020},
  }

@inproceedings{hafner2019learning,
  author    = {Danijar Hafner and Timothy Lillicrap and Ian Fischer and
               Ruben Villegas and David Ha and Honglak Lee and James Davidson},
  title     = {Learning Latent Dynamics for Planning from Pixels},
  booktitle = {Proceedings of the 36th International Conference on Machine Learning},
  series    = {Proceedings of Machine Learning Research},
  publisher = {PMLR},
  year      = {2019}
}

@inproceedings{hafner2020dream,
  author    = {Danijar Hafner and Timothy Lillicrap and Jimmy Ba and
               Mohammad Norouzi},
  title     = {Dream to Control: Learning Behaviors by Latent Imagination},
  booktitle = {International Conference on Learning Representations},
  year      = {2020}
}

@inproceedings{hafner2021mastering,
  author    = {Danijar Hafner and Timothy Lillicrap and Mohammad Norouzi and
               Jimmy Ba},
  title     = {Mastering Atari with Discrete World Models},
  booktitle = {International Conference on Learning Representations},
  year      = {2021}
}

@article{hafner2025mastering,
  author  = {Danijar Hafner and Jurgis Pasukonis and Jimmy Ba and
             Timothy Lillicrap},
  title   = {Mastering diverse control tasks through world models},
  journal = {Nature},
  year    = {2025},
}

@InProceedings{wu2022daydreamerworldmodelsphysical,
  title = 	 {DayDreamer: World Models for Physical Robot Learning},
  author =       {Wu, Philipp and Escontrela, Alejandro and Hafner, Danijar and Abbeel, Pieter and Goldberg, Ken},
  booktitle = 	 {Proceedings of The 6th Conference on Robot Learning},
  pages = 	 {2226--2240},
  year = 	 {2023},
  volume = 	 {205},
  series = 	 {Proceedings of Machine Learning Research},
  month = 	 {14--18 Dec},
  publisher =    {PMLR}
}

@InProceedings{pmlr-v162-hansen22a,
  title = 	 {Temporal Difference Learning for Model Predictive Control},
  author =       {Hansen, Nicklas A and Su, Hao and Wang, Xiaolong},
  booktitle = 	 {Proceedings of the 39th International Conference on Machine Learning},
  year = 	 {2022},
  editor = 	 {Chaudhuri, Kamalika and Jegelka, Stefanie and Song, Le and Szepesvari, Csaba and Niu, Gang and Sabato, Sivan},
  series = 	 {Proceedings of Machine Learning Research},
  month = 	 {17--23 Jul}}

@inproceedings{ICLR2024_cf73d57b,
 author = {Hansen, Nick and Su, Hao and Wang, Xiaolong},
 booktitle = {International Conference on Learning Representations},
 editor = {B. Kim and Y. Yue and S. Chaudhuri and K. Fragkiadaki and M. Khan and Y. Sun},
 title = {TD-MPC2: Scalable, Robust World Models for Continuous Control},
 year = {2024}
}

@inproceedings{zhu2025uwm,
    author    = {Zhu, Chuning and Yu, Raymond and Feng, Siyuan and Burchfiel, Benjamin and Shah, Paarth and Gupta, Abhishek},
    title     = {Unified World Models: Coupling Video and Action Diffusion for Pretraining on Large Robotic Datasets},
    booktitle = {Proceedings of Robotics: Science and Systems (RSS)},
    year      = {2025},
}

@inproceedings{ajay2023decision,
  author    = {Anurag Ajay and Yilun Du and Abhi Gupta and Joshua Tenenbaum and Tommi Jaakkola and Pulkit Agrawal},
  title     = {Is Conditional Generative Modeling All You Need for Decision Making?},
  booktitle = {International Conference on Learning Representations},
  year      = {2023}
}

@inproceedings{ho2022video,
 author = {Ho, Jonathan and Salimans, Tim and Gritsenko, Alexey and Chan, William and Norouzi, Mohammad and Fleet, David},
 booktitle = {Advances in Neural Information Processing Systems},
 doi = {10.52202/068431-0628},
 pages = {8633--8646},
 publisher = {Curran Associates, Inc.},
 title = {Video Diffusion Models},
 volume = {35},
 year = {2022}
}

@inproceedings{micheli2023transformers,
  author    = {Micheli, Vincent and Alonso, Eloi and Fleuret, Fran{\c{c}}ois},
  title     = {Transformers are Sample-Efficient World Models},
  booktitle = {International Conference on Learning Representations},
  year      = {2023}
}

@inproceedings{janner2019mbpo,
  author    = {Janner, Michael and Fu, Justin and Zhang, Marvin and Levine, Sergey},
  title     = {When to Trust Your Model: Model-Based Policy Optimization},
  booktitle = {Advances in Neural Information Processing Systems},
  year      = {2019}
}

@inproceedings{
li2025robotic,
title={Robotic World Model: A Neural Network Simulator for Robust Policy Optimization in Robotics},
author={Chenhao Li and Andreas Krause and Marco Hutter},
booktitle={NeurIPS 2025 Workshop on Embodied World Models for Decision Making},
year={2025}
}

@inproceedings{
li2026uncertaintyaware,
title={Uncertainty-Aware Robotic World Model Makes Offline Model-Based Reinforcement Learning Work on Real Robots},
author={Chenhao Li and Andreas Krause and Marco Hutter},
booktitle={ICLR 2026 the 2nd Workshop on World Models: Understanding, Modelling and Scaling},
year={2026}
}

@article{review_2026_wm,
  title={World model for robot learning: A comprehensive survey},
  author={Hou, Bohan and Li, Gen and Jia, Jindou and An, Tuo and Guo, Xinying and Leng, Sicong and Geng, Haoran and Ze, Yanjie and Harada, Tatsuya and Torr, Philip and others},
  journal={The International Journal of Robotics Research},
  year={2026}}

@inproceedings{NEURIPS2024_6bdde037,
 author = {Alonso, Eloi and Jelley, Adam and Micheli, Vincent and Kanervisto, Anssi and Storkey, Amos and Pearce, Tim and Fleuret, Fran\c{c}ois},
 booktitle = {Advances in Neural Information Processing Systems},
 editor = {A. Globerson and L. Mackey and D. Belgrave and A. Fan and U. Paquet and J. Tomczak and C. Zhang},
 title = {Diffusion for World Modeling: Visual Details Matter in Atari},
 year = {2024}
}

@ARTICLE{10449722,
  author={Qi, Ji and Gao, Haibo and Su, Huanli and Huo, Mingying and Yu, Haitao and Deng, Zongquan},
  journal={IEEE Transactions on Industrial Electronics}, 
  title={Reinforcement Learning and Sim-to-Real Transfer of Reorientation and Landing Control for Quadruped Robots on Asteroids}, 
  year={2024},
}

@article{
MOE/scirobotics,
author = {Chuanyu Yang  and Kai Yuan  and Qiuguo Zhu  and Wanming Yu  and Zhibin Li },
title = {Multi-expert learning of adaptive legged locomotion},
journal = {Science Robotics},
year = {2020},
}

@INPROCEEDINGS{10801816,
  author={Song, Wenxuan and Zhao, Han and Ding, Pengxiang and Cui, Can and Lyu, Shangke and Fan, Yaning and Wang, Donglin},
  booktitle={2024 IEEE/RSJ International Conference on Intelligent Robots and Systems (IROS)}, 
  title={GeRM: A Generalist Robotic Model with Mixture-of-experts for Quadruped Robot}, 
  year={2024},
}

@INPROCEEDINGS{11246585,
  author={Huang, Runhan and Zhu, Shaoting and Du, Yilun and Zhao, Hang},
  booktitle={2025 IEEE/RSJ International Conference on Intelligent Robots and Systems (IROS)}, 
  title={MoE-Loco: Mixture of Experts for Multitask Locomotion}, 
  year={2025},
}

@article{schulman2017proximalpolicyoptimizationalgorithms,
  title   = {Proximal Policy Optimization Algorithms},
  author  = {Schulman, John and Wolski, Filip and Dhariwal, Prafulla
             and Radford, Alec and Klimov, Oleg},
  journal = {arXiv preprint arXiv:1707.06347},
  year    = {2017}
}

@inproceedings{kingma2014autoencoding,
  author    = {Kingma, Diederik P. and Welling, Max},
  title     = {Auto-Encoding Variational Bayes},
  booktitle = {International Conference on Learning Representations (ICLR)},
  year      = {2014}
}

@ARTICLE{legged_rl,
  author={Yan, Chengzhen and Jiang, Yiming and Liu, Qingchen and Qin, Jiahu and Ma, Qichao and Wang, Yaonan},
  journal={IEEE/ASME Transactions on Mechatronics}, 
  title={Constraint-Aware Adaptation: Bridging Model-Based Control With Reinforcement Learning for Quadruped Versatility}, 
  year={2026},
  volume={31},
  number={2},
  pages={1975-1986},
  doi={10.1109/TMECH.2025.3616641}}

@ARTICLE{legged_loco,
  author={Sun, Hao and Yang, Junjie and Jia, Yinghao and Wang, Changhong},
  journal={IEEE/ASME Transactions on Mechatronics}, 
  title={Online Hierarchical Planning for Multicontact Locomotion Control of Quadruped Robots}, 
  year={2025},
  volume={30},
  number={3},
  pages={1718-1728},
  doi={10.1109/TMECH.2024.3412920}}

@ARTICLE{world_model_simreal,
  author={Jiang, Taoran and Guan, Yixuan and Ma, Liqian and Xu, Jing and Meng, Jiaojiao and Chen, Weihang and Zeng, Zecui and Li, Lusong and Wu, Dan and Chen, Rui},
  journal={IEEE Transactions on Robotics}, 
  title={DexSim2Real$^{\mathbf{2}}$: Building Explicit World Model for Precise Articulated Object Dexterous Manipulation}, 
  year={2025},
  volume={41},
  number={},
  pages={4360-4379},
  doi={10.1109/TRO.2025.3584504}}

@ARTICLE{tase_leg_nav,
  author={Yan, Chengzhen and Jiang, Yiming and Liu, Qingchen and Qin, Jiahu},
  journal={IEEE Transactions on Automation Science and Engineering}, 
  title={Learning Policy-Dependent Traversability for Terrain-Aware Quadruped Navigation}, 
  year={2026},
  volume={23},
  number={},
  pages={10325-10336},
  doi={10.1109/TASE.2026.3696520}}

@ARTICLE{tase_leg_perception,
  author={Luo, Aocheng and Li, Dongyue and Wang, Shaoan and Kong, Shihan and Zhu, Kaiwei and Yu, Junzhi},
  journal={IEEE Transactions on Automation Science and Engineering}, 
  title={Perceptive Locomotion and Navigation for Quadruped Robots via Depth-Based Representation}, 
  year={2026},
  volume={23},
  number={},
  pages={8672-8684},
  doi={10.1109/TASE.2026.3687076}}

@ARTICLE{tase_motl,
  author={Fang, Xing and Li, Zhiheng and Chen, Yanyun and Tan, Wenhao and Zhang, Mingxing and Song, Ran and Zhang, Wei},
  journal={IEEE Transactions on Automation Science and Engineering}, 
  title={MoTL: Modality-Balanced Terrain-Aware Locomotion Learning for Quadruped Robots}, 
  year={2026},
  volume={23},
  number={},
  pages={11868-11880},
  doi={10.1109/TASE.2026.3706100}}

@article{jfr_Inspection,
author = {Li, Yuxuan and Meng, Linlong and Yang, Liangjing and Nishimura, Yuki and Yu, Weilei and Hu, Hengda and Narazaki, Yasutaka},
title = {QRIVAS: Quadruped Robot-Based Intelligent Visual Acquisition System for Bridge Component Inspection},
journal = {Journal of Field Robotics},
volume = {43},
number = {7},
pages = {4323-4340},
doi = {https://doi.org/10.1002/rob.70245},
url = {https://onlinelibrary.wiley.com/doi/abs/10.1002/rob.70245},
eprint = {https://onlinelibrary.wiley.com/doi/pdf/10.1002/rob.70245},
year = {2026}
}

\end{document}